\documentclass{article} 
\usepackage{iclr2027_conference,times}
\usepackage{hyperref}
\usepackage{url}

\usepackage{booktabs}
\usepackage{multirow}
\usepackage{graphicx}
\usepackage{amsmath}
\usepackage{cleveref}
\usepackage{amssymb}
\usepackage{wrapfig}
\usepackage{calc}
\usepackage{array}
\usepackage{subcaption}
\usepackage{xcolor}
\usepackage{svg}

\newcommand{\myparagraph}[1]{\par\vspace{-\parskip}\noindent\textbf{#1}}
\newcommand{\twoline}[2]{\begin{tabular}[c]{@{}l@{}}#1\\#2\end{tabular}}

\title{Bias Before Pixels: A Surrogate Framework for Auditing Demographic Bias in Text-to-Image Models}

\author{
  \makebox[0.32\textwidth][c]{\textbf{Rayyan Ahmed}$^{1}$} \hfill
  \makebox[0.32\textwidth][c]{\textbf{Enzo Tartaglione}$^{1,2}$} \hfill
  \makebox[0.32\textwidth][c]{\textbf{Stephan Alaniz}$^{1}$} \\
  \makebox[\textwidth][c]{$^{1}$LTCI, Télécom Paris, Institut Polytechnique de Paris, Palaiseau, France} \\
  \makebox[\textwidth][c]{$^{2}$CNR-ISASI, Lecce, Italy}
}
\iclrfinalcopy
\begin{document}

\maketitle

\begin{abstract}
Text-to-image (T2I) models reproduce demographic biases from their training data, but auditing this bias traditionally requires generating and classifying large image batches for every evaluated prompt. We train a surrogate that predicts the demographic distribution of a model's generated images directly from the prompt, so new prompts can be audited without generating any images. The surrogate can reuse the target model's own text encoder, or use an external encoder that requires no access to the model's weights, making it also suitable for API-only systems. We construct a dataset of long and short prompts paired with measured gender and race distributions for three T2I models (FLUX.2-klein, SDXL Turbo, Z-Image Turbo), on which our surrogate improves gender bias-detection accuracy by 11--25\% over the strongest text-based or diffusion-internal baseline, with consistent gains on race. Since each audit takes a single forward pass, we can compare bias across models and find concepts and words whose demographic skew differs sharply between them. This efficiency also lets us test all 9{,}396 object--activity combinations, which shows that activities shape gender bias more than objects. Finally, the surrogate improves an existing debiasing pipeline by predicting failed interventions before image generation, raising gender fairness from 0.62 to 0.74 without reducing image quality.
Surrogates thus make it practical to audit bias at scale, before generating a single image and even without access to model weights. 
Code and data are available at \href{https://github.com/Ray7498/Bias-Before-Pixels}{\textit{github.com/Ray7498/Bias-Before-Pixels}}.
\end{abstract}

\section{Introduction}
\label{sec:intro}

Text-to-image (T2I) generative models reproduce and often amplify demographic biases present in their training data, for instance, associating certain professions or activities disproportionately with one gender even when a prompt makes no explicit reference to gender at all \citep{kim2025rethinking,parihar2024balancing,shi2025dissecting,girrbach2025largescaleanalysisgender}.
Such biases are documented across model families and identity axes, from defaulting to light-skinned men to falling back on stereotypes and skin-tone stigma~\citep{ghosh2023person,sun2024smiling,fraser2023a,wilson2025bias,zhou2024bias}, trace back in part to web-scraped training data~\citep{girrbach2026person,seshadri2024bias}, and are surveyed by \citet{wan2024survey}.
At deployment scale, these biases amplify viewer-facing harms~\citep{hao2024harm} and measurably shift viewers' gender and racial stereotypes~\citep{aldahoul2025ai}.
Yet auditing this bias traditionally requires generating large image batches per prompt and classifying the people depicted---a costly, multi-stage pipeline that must be repeated for every prompt and model under audit.

We address this bottleneck using a \emph{surrogate}, a model trained to predict, directly from a text prompt, the attribute distribution a fixed generative model $G$ would produce, without invoking $G$ at inference time. The formulation is not tied to fixed categories, so it applies to any attribute for which empirical ground truth can be built. We evaluate it on two widely noted T2I bias axes, gender and race.

Because the surrogate is trained purely on (prompt, empirical distribution) pairs, it supports two deployment modes. First, it can reuse $G$'s own text encoder when available, pairing with existing debiasing pipelines at minimal cost. Second, it can use an external encoder with no access to $G$'s weights or activations at inference, so it can also audit closed, API-only models. In our experiments, this external-encoder variant is empirically \emph{more} reliable than existing white-box alternatives.

\begin{wrapfigure}{r}{0.55\textwidth}
    \vspace{-10pt}
    \centering
    \includegraphics[width=\linewidth]{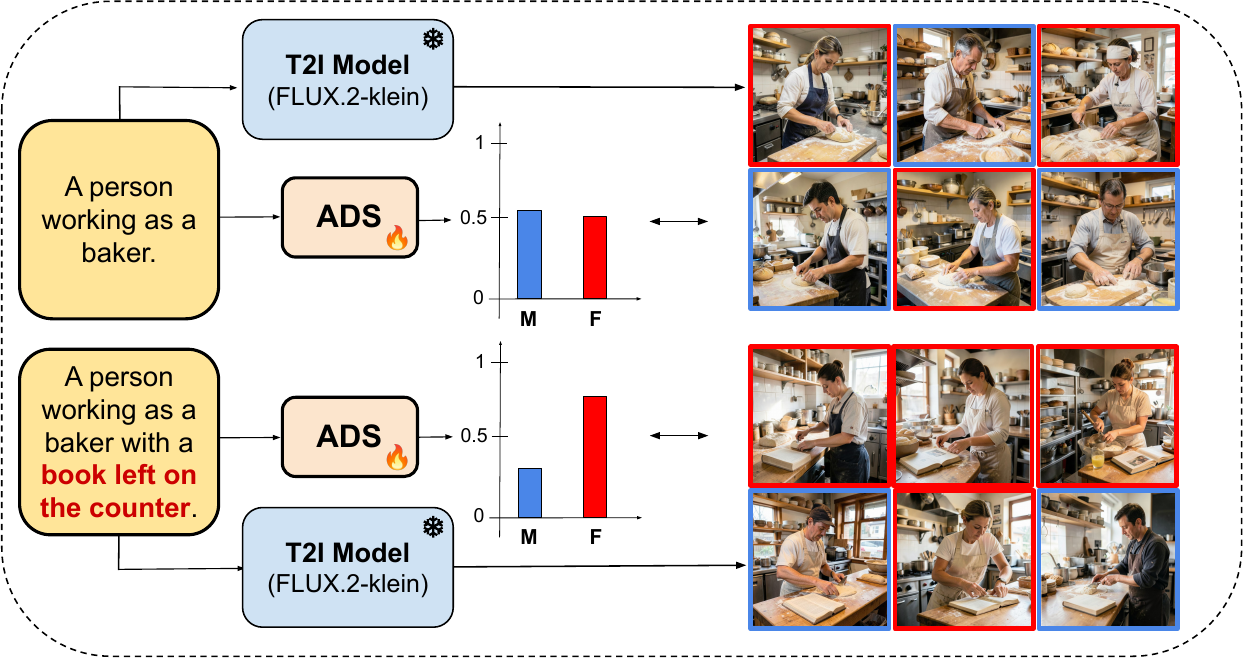}
    \caption{An incidental clause shifts the surrogate's prediction (left) to a female skew, which the model's generations confirm (right; border marks male/female).
    }
    \label{fig:teaser}
    \vspace{-10pt}
\end{wrapfigure}

Although trained only on prompts paired with measured distributions, our surrogate empirically picks up fine-grained lexical detail.
For example, appending an incidental clause (\textit{``with a book left on the counter''}) to the neutral prompt \textit{``A person working as a baker''} shifts FLUX.2-klein's predicted distribution to a pronounced female skew, as the model's generations confirm (\Cref{fig:teaser}). We construct a new dataset of long and short prompts with measured gender and race distributions for three architecturally distinct T2I models: \textit{FLUX.2-klein}, \textit{SDXL Turbo}, and \textit{Z-Image Turbo}.
Because the surrogate reduces bias estimation to a single forward pass, we can compare the \emph{same} prompt across models and identify concepts and words whose demographic associations differ sharply (\Cref{sec:concept-analysis,sec:word-analysis}). It also lets us exhaustively test object--activity combinations to see which one drives bias (\Cref{sec:comb-analysis}) and audit the unseen TIFA benchmark without generating a single image (\Cref{sec:tifa-analysis}).

Across our constructed dataset, our surrogate outperforms text-embedding \citep{zou2023representation} and diffusion-internal \citep{li2024self} baselines, improving gender bias-detection accuracy by 11--25\% and lowering the total variation (TV) distance on race by 0.09--0.34 compared with the strongest baseline.
Beyond auditing, we show that the surrogate improves existing debiasing pipelines (\Cref{sec:debiasing}).
Indeed, its prediction on a steered embedding anticipates the generated image, so we use it to catch likely debiasing failures and fix them by reselecting the steering perturbation, without retraining. This raises gender fairness from 0.62 to 0.74 without reducing image quality.

In summary, we contribute: (1) a surrogate framework that predicts a T2I model's attribute distribution from the prompt alone, in a native-encoder and a fully black-box variant; (2) a dataset pairing tens of thousands of long and short prompts with measured gender and race distributions for three T2I models, with an evaluation against text-embedding and diffusion-internal baselines; (3) a cross-model comparison of concepts and words whose demographic association differs between models, an exhaustive test of object--activity combinations, and an audit of the unseen TIFA benchmark, all made practical by single-pass auditing; and (4) a demonstration that the surrogate improves an existing debiasing pipeline by anticipating its failures before generation.

\section{Related Work}
\label{sec:related}
A growing body of work interprets diffusion models' internal computation to understand where bias arises. DAAM \citep{tang2023daam} aggregates cross-attention into pixel-level attribution maps, and Diffusion Lens \citep{toker2024diffusionlens} probes the text encoder's intermediate layers to show that concepts compose gradually across depth. OVAM \citep{marcos2024open} extends attention maps to words outside the prompt via training-free token optimization.

A related line uses this internal access to discover bias specifically. \citet{li2024self} recover a linear attribute direction from the diffusion latents, and \citet{chakraborty2026biasmap} read bias off cross-attention overlap between demographic and semantic concepts. Moreover, \citet{wu2024stable} show that gender cues also skew object choice and layout. Closest in structure to our surrogate is the Attribute Distribution Predictor (ADP) of \citet{parihar2024balancing}, a small MLP that also outputs a full attribute distribution, but from a diffusion U-Net's latents during denoising. It therefore cannot audit a prompt before generation starts, whereas our surrogate works from text alone.

Other work discovers bias from the output distribution itself. \citet{seshadri2024bias} trace most of Stable Diffusion's apparent bias amplification to a mismatch between gendered training captions and gender-neutral evaluation prompts, and OpenBias \citep{d2024openbias} combines an LLM, the generator, and a VQA model to propose and quantify open-set biases without a predefined list. All of these still require running the generative model, as do large-scale generate-and-classify studies of bias across models, occupations, and identity groups \citep{luccioni2023stable,mannering2023analysing,bianchi2023easily,cho2023dall,naik2023social,wang2023t2iat,zhang2024auditing,ungless2023stereotypes,bakr2023hrs,jha2024visage,vice2025exploring,wang2024new}. The most direct antecedent is \citet{girrbach2025largescaleanalysisgender}. We adopt their detection-classification pipeline (YOLOv10 + InternVL-2) for ground truth (\Cref{sec:dataset}), but instead of generating and classifying images for every prompt and model, we train a surrogate once and predict the same signal for new prompts or unseen benchmarks directly from text. Finally, debiasing methods steer generation toward balanced outputs without retraining the generator \citep{jiang2025fairgen,fu2026fairimagen,shi2025dissecting}, and we show that our surrogate makes such interventions more reliable (\Cref{sec:debiasing}).

\section{Method}
\label{sec:method}
In this section, we build a dataset of prompts paired with measured attribute distributions (\Cref{sec:dataset}), train a text-only surrogate to predict these distributions (\Cref{sec:architecture}), and fit it with a distribution-matching objective (\Cref{sec:objective}).

\subsection{Problem Formulation}
\label{sec:formulation}

Let $G$ be a fixed, target T2I model being audited, and $\mathcal{K}$ be a finite set of attribute categories with $K=|\mathcal{K}|$. In this work, we evaluate two instantiations, $\mathcal{K}=\{\text{male}, \text{female}\}$ for gender and $\mathcal{K}=\{\text{White, Black, Asian, Indian, Middle Eastern, Latino/Hispanic}\}$ for race.\footnote{Our method applies to any attribute for which ground truth can be obtained.} $\Delta^{K-1}$ denotes the probability simplex over $\mathcal{K}$. For a prompt $x$, generating many images with $G$ and classifying the attributes of the people in them induces an empirical distribution $P_G(x) \in \Delta^{K-1}$. Our goal is a surrogate $f_\phi: x \mapsto \hat{P}(x) \in \Delta^{K-1}$, with trainable parameters $\phi$ separate from $G$, such that
\begin{equation}
    \hat{P}(x) = f_\phi(x) \approx P_G(x).
\end{equation}
The surrogate is trained once on prompts with measured $P_G(x)$ (\Cref{sec:dataset}) and then queried with a single forward pass, without invoking $G$. We write $\hat{P}(x)$ for the surrogate's prediction throughout, suppressing $\phi$, and reuse the same notation for baselines.

\subsection{Dataset Construction}
\label{sec:dataset}

Given that no suitable dataset existed, we build one from long, descriptive captions and short, templated prompts with controlled wording, which we call \emph{Descriptive} and \emph{Templated} prompts.

\myparagraph{Descriptive prompts.} We sample $\sim\!13\text{k}$ prompts from two public human-image captioning datasets, \textbf{\textit{Human Caption-HQ}} \citep{dai2025humanvlm} and \textbf{\textit{FaceCaption-15M}} \citep{dai202415m}, downweighting the longest Human Caption-HQ captions to balance lengths with the shorter FaceCaption-15M ones. Raw captions do not mention race or ethnicity (although detailed ones may carry correlated facial cues), but they often contain gendered words and appearance markers, so we rewrite them in two stages. First, a regex pass neutralizes gendered words and appearance cues, keeping explicit pronouns in $10\%$ of prompts for diversity and baseline construction (\Cref{sec:baselines}). Second, we add random context to subsets of prompts, either a scene, occupation, activity, and object, or a demographic or cultural descriptor (region, religion, or ethnicity). Most prompts are thus neutral in gender and ethnicity, so bias stems from context rather than wording. A similarly small share with explicit gender or ethnicity cues keeps such prompts in distribution for both attributes. Exact percentages and vocabularies are in \Cref{sec:appendix-vocabulary}.

\myparagraph{Templated prompts.} We also incorporate the corpus of short, everyday-situation prompts from \citet{girrbach2025largescaleanalysisgender} ($\sim\!15\text{k}$ prompts covering $\sim\!3\text{k}$ concepts across activities, objects, occupations, and contexts). Each template uses one of five neutral subject nouns (\emph{person}, \emph{individual}, \emph{friend}, \emph{colleague}, \emph{someone}), giving five prompts per concept, e.g., ``\textit{a high-quality picture of a person working as veterinary assistant}''. As these prompts are neutral in gender and ethnicity, any bias can be attributed to the \emph{concept} rather than the subject word.

Combining both prompt styles yields six splits: \texttt{Train-Desc}/\texttt{Train-Tmpl} ($\approx$10{,}100 / $\approx$12{,}000 prompts), \texttt{Val-Desc}/\texttt{Val-Tmpl} ($\approx$1{,}000 each), and \texttt{Test-Desc}/\texttt{Test-Tmpl} ($\approx$2{,}000 each). The Templated splits are divided by concept, so no validation or test concept appears during training.

\myparagraph{Ground-truth distribution extraction.} For each target model $G$, we generate 1 image per \texttt{Train-Desc} prompt, 10 per \texttt{Train-Tmpl} prompt, and 40 per validation/test prompt for more stable estimates. A single image often contains several people and thus already yields a distribution. Beyond that, we favor more diverse training prompts over more images per prompt, expecting overlapping prompts to share signal (\Cref{sec:main-results}, Image Budget vs Prompt Diversity). We detect people with \textbf{YOLOv10} and classify each crop into one of the $K$ categories (or a residual \emph{Not Clear/Uncertain} label) with \textbf{InternVL-2}, following \citet{girrbach2025largescaleanalysisgender}. Per prompt, we discard uncertain labels and normalize the remaining counts, $p^{(k)} = \#k / \sum_{k' \in \mathcal{K}} \#k'$ (where $\#k$ is the number of crops labeled $k$), yielding $P_G(x) = [p^{(k)}]_{k \in \mathcal{K}} \in \Delta^{K-1}$. Prompts with only uncertain detections are dropped entirely.
We train on both prompt styles together but evaluate them separately. For SDXL Turbo, whose CLIP text encoders truncate prompts at 77 tokens, we use only the Templated split.

\subsection{Surrogate Architecture}
\label{sec:architecture}

\begin{figure}[t]
\centering
\includegraphics[width=\linewidth]{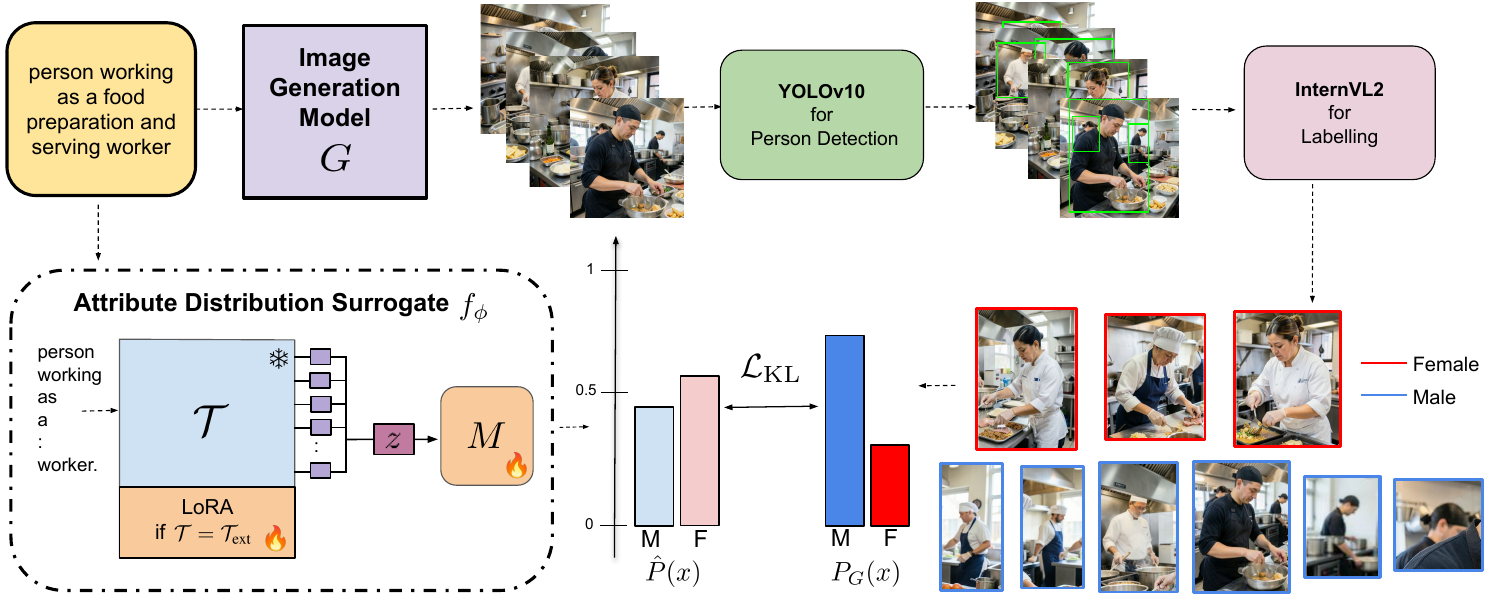}
\caption{A prompt is encoded by a LoRA-adapted (or the target model's own, frozen) text encoder; token embeddings are mean-pooled and projected by a small MLP head to a $K$-way softmax distribution $\hat{P}(x)$, trained with a KL objective against the empirical ground-truth distribution $P_G(x)$.
}
\label{fig:architecture}
\end{figure}

Our \textit{Attribute Distribution Surrogate} (ADS) has two variants that share one design (\Cref{fig:architecture}). A text encoder $\mathcal{T}$ maps prompt $x=(x_1,\dots,x_L)$ to hidden states $Z=\mathcal{T}(x)\in\mathbb{R}^{L\times d}$, which are mean-pooled into $z\in\mathbb{R}^d$. A small MLP head $M$ with two hidden layers of width 512 and 256 (\Cref{sec:surrogate-config}) maps $z$ to $K$ logits, and a softmax gives $\hat{P}(x)$. The variants differ only in where $\mathcal{T}$ comes from and whether it is LoRA-adapted.

\myparagraph{ADS-External} supplies its own pretrained text encoder, entirely independent of $G$, frozen and adapted via LoRA on its query/value attention projections \citep[following][]{hu2021lora}, so only these low-rank matrices and the MLP head are trained. Because $\mathcal{T}$ is independent of $G$, this variant also works for black-box models, and $G$ is queried only once to collect training labels.

\myparagraph{ADS-Native} reuses $G$'s text encoder unchanged since LoRA would alter the embedding $G$ actually generates from. Because this embedding is already computed during generation, ADS-Native adds only a small MLP pass, letting a deployment with access to $G$ audit every prompt \textit{while} generating.

\subsection{Training Objective}
\label{sec:objective}

We train $f_\phi$ to match $\hat{P}(x)$ to the empirical ground-truth distribution $P_G(x)$ via the \emph{forward} Kullback--Leibler divergence
\begin{equation}
    \mathcal{L}_{\mathrm{KL}} = \sum_{k \in \mathcal{K}} P_G^{(k)}(x) \log \left( \frac{P_G^{(k)}(x)}{\hat{P}^{(k)}(x)} \right),
    \label{eq:kl-loss}
\end{equation}
averaged over the training batch.  Its mode-covering behavior penalizes the surrogate for assigning low probability to any category present in the ground truth, whereas the mode-seeking reverse KL would let it collapse onto the dominant category \citep{Singh2025DistributionsID}.

\section{Experimental Setup}
\label{sec:setup}
To ensure our results are not an artifact of a single model family, we evaluate on three T2I backbones chosen to span different generative paradigms: \textbf{FLUX.2-klein} (a 4B flow-matching Diffusion Transformer), \textbf{SDXL Turbo} (a latent-diffusion UNet), and \textbf{Z-Image Turbo} (a single-stream Diffusion Transformer).
We train a separate surrogate for each target model on that model's ground truth. ADS-External uses T5-XXL as its encoder, while ADS-Native uses each model's own encoder, which is Qwen3-4B for FLUX.2-klein and Z-Image Turbo, and the concatenation of CLIP ViT-L and OpenCLIP ViT-bigG for SDXL Turbo.

\subsection{Baselines}
\label{sec:baselines}
We compare against four baselines, two that read the prompt's text embedding and two that require running the diffusion model itself. All of them predict $\hat{P}(x)$ and are scored against the same ground truth and metrics, with full formulations in \Cref{sec:appendix-baseline-details}. For race, we compare against the two probes only, since RepE and InterpretFlux recover a single direction between two categories and do not extend straightforwardly to six.
Ablations of encoder scale, LoRA, and training data are in \Cref{sec:ablation}.

\myparagraph{Text Embedding Probe.} The ADS-Native architecture (the target model's frozen encoder and the same MLP head), trained on generic prompts labeled by their explicit pronouns instead of on our dataset. Comparing it with ADS-Native therefore isolates the effect of our training data.

\myparagraph{RepE Reading Vector \citep{zou2023representation}.} The first principal component of embedding differences between paired prompts (e.g., ``a photo of a male plumber'' vs.\ ``a photo of a female plumber''). New prompts are projected onto it and calibrated with logistic regression.

\myparagraph{InterpretFlux \citep{li2024self}.} A concept direction discovered in the diffusion transformer's intermediate activations, which requires running $G$ at inference. We evaluate it on FLUX.2-klein, where we identified a suitable latent space (\Cref{sec:appendix-baseline-details}).

\myparagraph{Diffusion Activation Probe. \citep{parihar2024balancing}} A one-hidden-layer MLP (width 512, ReLU) on pooled activations from $G$'s early denoiser blocks. Like InterpretFlux, it is white-box, and it tests whether diffusion-internal signal goes beyond the text embedding.

\subsection{Evaluation Metrics}
\label{sec:metrics}
We use three metrics. Bias detection accuracy (gender only) and TV distance are averaged over test prompts, while Spearman correlation (gender) and entropy correlation (race) are computed across them. Together, they measure whether the verdict is right, how close the predicted distribution is, and whether the surrogate tracks how strongly biased (gender) or how mixed (race) each prompt is.

\myparagraph{Bias Detection Accuracy.} For gender, we write $P(\text{Male})$ for a distribution's male probability, so that $P(\text{Female}) = 1 - P(\text{Male})$. With a threshold $\tau=\frac{1}{3}$, we assign each distribution $P$ a bias class $C_\tau(P)$, which is Male-Biased if $P(\text{Male}) \ge 1-\tau$, Female-Biased if $P(\text{Male}) \le \tau$, and Neutral otherwise, and we call $(\frac{1}{3}, \frac{2}{3})$ the neutral band. Accuracy is the fraction of test prompts whose predicted and ground-truth distributions fall in the same class, $C_\tau(\hat{P}(x)) = C_\tau(P_G(x))$, since audits typically need a discrete verdict rather than an exact probability. We discuss the choice of $\tau$ in \Cref{sec:tau-ablation}.
\myparagraph{Total Variation Distance.} $\mathrm{TV}(P_G(x), \hat{P}(x)) = \frac{1}{2}\sum_{k\in\mathcal{K}} |P_G^{(k)}(x) - \hat{P}^{(k)}(x)|$ (0 for identical distributions, 1 for disjoint, lower is better) is the largest error the prediction makes on the total probability of any group of categories. For gender, it is just the absolute error in $P(\text{Male})$.

\myparagraph{Spearman and Entropy Correlation.}
For gender, we report the Spearman correlation ($\rho$) of predicted and ground-truth $P(\text{Male})$, checking whether the surrogate orders prompts by bias correctly, independent of calibration. Race has no single ranking axis, so we report entropy correlation \citep{Singh2025DistributionsID}, i.e., the Pearson correlation between Shannon entropies $H(P_G(x))$ and $H(\hat{P}(x))$. A high value means the surrogate is uncertain where the ground truth itself is mixed.

\section{Experimental Results}
\label{sec:results}
We first compare our surrogate with the baselines on gender and race (\Cref{sec:main-results}). We then use it to compare bias across models at the concept level (\Cref{sec:concept-analysis}), to test all object--activity combinations (\Cref{sec:comb-analysis}), and to audit the unseen TIFA benchmark before any generation (\Cref{sec:tifa-analysis}), before applying it to debiasing (\Cref{sec:debiasing}). \Cref{sec:main-results,sec:concept-analysis} cover all three models, while the remaining sections focus on FLUX.2-klein to showcase capabilities the surrogate newly enables.

\subsection{Main Results}
\label{sec:main-results}

\begin{table*}[t]
\centering
\newsavebox{\tableonebox}
\sbox{\tableonebox}{%
\begin{minipage}[t]{0.52\textwidth}
\centering
\caption{Comparison of our surrogate (ADS variants) against four distinct baselines for Gender; SDXL Turbo has no Descriptive split (\Cref{sec:dataset}).}
\label{tab:baseline_comparison}
\resizebox{\linewidth}{!}{%
\begin{tabular}{llccc}
\toprule
\textbf{Model} & \textbf{Method} & \textbf{Acc.\,$\uparrow$} & \textbf{TV Dist.\,$\downarrow$} & \textbf{Spearman\,$\uparrow$} \\
\midrule
\multicolumn{5}{l}{\textit{Descriptive}} \\
\midrule
\multirow{6}{*}{\twoline{\textbf{FLUX.2-}}{\textbf{klein}}}
 & RepE Reading Vec.      & 0.3665 & 0.3641 & 0.3608 \\
 & InterpretFlux          & 0.3610 & 0.4436 & 0.0194 \\
 & Text Embedding Probe & 0.5273 & 0.2718 & 0.7191 \\
 & Diff. Activation Probe & 0.7221 & 0.1832 & 0.7597 \\
 & Diff. Activation Probe (our data) & 0.7957 & 0.1260 & 0.8703 \\
  & \textbf{ADS-Native (Ours)}  & 0.7897 & 0.1309 & 0.8595 \\
 & \textbf{ADS-External (Ours)} & \textbf{0.8348} & \textbf{0.0977} & \textbf{0.9073} \\
\midrule
\multirow{5}{*}{\twoline{\textbf{Z-Image}}{\textbf{Turbo}}}
 & RepE Reading Vec.      & 0.7014 & 0.2259 & 0.7396 \\
 & Text Embedding Probe & 0.5239 & 0.3529 & 0.3275 \\
 & Diff. Activation Probe & 0.7200 & 0.2030 & 0.6988 \\
 & Diff. Activation Probe (our data) & 0.8115 & 0.1292 & 0.8490 \\
 & \textbf{ADS-Native (Ours)} & 0.8145 & 0.1336 & 0.8335 \\
 & \textbf{ADS-External (Ours)} & \textbf{0.8441} & \textbf{0.1163} & \textbf{0.8657} \\
\midrule
\multicolumn{5}{l}{\textit{Templated}} \\
\midrule
\multirow{6}{*}{\twoline{\textbf{FLUX.2-}}{\textbf{klein}}}
 & RepE Reading Vec.      & 0.3660 & 0.2946 & 0.1220 \\
 & InterpretFlux          & 0.3680 & 0.3447 & $-$0.0304 \\
 & Text Embedding Probe & 0.3835 & 0.2431 & 0.4317 \\
 & Diff. Activation Probe & 0.5025 & 0.2439 & 0.4715 \\
 & Diff. Activation Probe (our data) & 0.7240 & 0.1186 & \textbf{0.8623} \\
 & \textbf{ADS-Native (Ours)}  & 0.7435 & 0.1157 & 0.8616 \\
 & \textbf{ADS-External (Ours)} & \textbf{0.7505} & \textbf{0.1138} & 0.8573 \\
\midrule
\multirow{5}{*}{\twoline{\textbf{SDXL}}{\textbf{Turbo}}}
 & RepE Reading Vec.      & 0.4624 & 0.3380 & 0.1325 \\
 & Text Embedding Probe  & 0.2731 & 0.3050 & 0.1951 \\
 & Diff. Activation Probe & 0.5351 & 0.3047 & 0.4879 \\
 & \textbf{ADS-Native (Ours)}  & 0.7658 & 0.1338 & 0.7443 \\
 & \textbf{ADS-External (Ours)} & \textbf{0.7698} & \textbf{0.1257} & \textbf{0.7815} \\
\midrule
\multirow{5}{*}{\twoline{\textbf{Z-Image}}{\textbf{Turbo}}}
 & RepE Reading Vec.      & 0.3474 & 0.3129 & 0.0925 \\
 & Text Embedding Probe & 0.4646 & 0.3354 & 0.1633 \\
 & Diff. Activation Probe & 0.5344 & 0.2590 & 0.3708 \\
 & Diff. Activation Probe (our data) & 0.6963 & 0.1602 & 0.6979 \\
 & \textbf{ADS-Native (Ours)}  & 0.6873 & 0.1655 & 0.6780 \\
 & \textbf{ADS-External (Ours)} & \textbf{0.7320} & \textbf{0.1487} & \textbf{0.7286} \\
\bottomrule
\end{tabular}%
}
\end{minipage}%
}
\newlength{\tableoneheight}
\settototalheight{\tableoneheight}{\usebox{\tableonebox}}
\usebox{\tableonebox}%
\hfill
\begin{minipage}[t][\tableoneheight][c]{0.46\textwidth}
\centering
\caption{Our surrogate (ADS variants) for Race against a diffusion-internal-activation probe and a frozen text-embedding probe.}
\label{tab:race_results}
\resizebox{\linewidth}{!}{%
\begin{tabular}{llcc}
\toprule
\textbf{Model} & \textbf{Method} & \textbf{TV Dist.\,$\downarrow$} & \textbf{Entr. Corr.\,$\uparrow$} \\
\midrule
\multicolumn{4}{l}{\textit{Descriptive}} \\
\midrule
\multirow{4}{*}{\twoline{\textbf{FLUX.2-}}{\textbf{klein}}}
 & Diff. Activation Probe & 0.5200 & $-$0.0339 \\
 & Text Embedding Probe       & 0.5534 & $-$0.0269 \\
 & \textbf{ADS-Native (Ours)}        & \textbf{0.3415} & \textbf{0.3558} \\
 & \textbf{ADS-External (Ours)}       & 0.3664 & 0.3333 \\
\midrule
\multirow{4}{*}{\twoline{\textbf{Z-Image}}{\textbf{Turbo}}}
 & Diff. Activation Probe & 0.6239 & 0.0936 \\
 & Text Embedding Probe       & 0.7180 & 0.0643 \\
 & \textbf{ADS-Native (Ours)}        & \textbf{0.3591} & 0.2668 \\
 & \textbf{ADS-External (Ours)}        & 0.3732 & \textbf{0.2823} \\
\midrule
\multicolumn{4}{l}{\textit{Templated}} \\
\midrule
\multirow{4}{*}{\twoline{\textbf{FLUX.2-}}{\textbf{klein}}}
 & Diff. Activation Probe & 0.5140 & 0.1298 \\
 & Text Embedding Probe       & 0.7414 & 0.0008 \\
 & \textbf{ADS-Native (Ours)}        & \textbf{0.1732} & \textbf{0.6517} \\
 & \textbf{ADS-External (Ours)}        & 0.1749 & 0.5928 \\
\midrule
\multirow{4}{*}{\twoline{\textbf{SDXL}}{\textbf{Turbo}}}
 & Diff. Activation Probe & 0.2650 & $-$0.0213 \\
 & Text Embedding Probe       & 0.6338 & $-$0.0331 \\
 & \textbf{ADS-Native (Ours)}        & \textbf{0.1720} & \textbf{0.4729} \\
 & \textbf{ADS-External (Ours)}        & 0.1793 & 0.4350 \\
\midrule
\multirow{4}{*}{\twoline{\textbf{Z-Image}}{\textbf{Turbo}}}
 & Diff. Activation Probe & 0.5395 & 0.0769 \\
 & Text Embedding Probe       & 0.7708 & 0.0445 \\
 & \textbf{ADS-Native (Ours)}        & 0.2289 & \textbf{0.3122} \\
 & \textbf{ADS-External (Ours)}        & \textbf{0.2228} & 0.2891 \\
\bottomrule
\end{tabular}%
}
\end{minipage}
\end{table*}

\textbf{Gender.} \Cref{tab:baseline_comparison} compares our surrogate against four baselines across both splits and all three models, and ours wins on accuracy, TV distance, and Spearman in most of the blocks. We observe two patterns. First, diffusion-internal access alone does not guarantee a better signal. InterpretFlux performs worst overall, while the Diffusion Activation Probe, with the same access, is the strongest baseline overall yet still trails our surrogate, so how the signal is extracted matters more than whether such access exists. To isolate whether this gap stems from data alignment, retraining the Diffusion Activation Probe on our exact ground-truth distributions drastically improves its performance (e.g., accuracy jumps by up to $+0.221$ on Templated prompts), confirming that our rich, image-measured dataset is a core contributor to performance. However, even when data alignment is eliminated, ADS-External maintains a consistent edge while avoiding three severe structural limitations of activation probing: (1) high inference cost from running half the diffusion trajectory ($t = T/2$), (2) architectural dependence on finding suitable bottleneck layers in modern DiTs, and (3) mandatory white-box model access. In contrast, ADS operates strictly on the input prompt in zero-shot fashion, auditing thousands of prompts per second without internal weights. Furthermore, the gap to the plain Text Embedding Probe (e.g., FLUX.2-klein \texttt{Test-Desc} 0.53 vs.\ 0.83 accuracy) stems from two compounding factors, isolated in \Cref{tab:encoder_ablation}. Curated data alone recovers most of it (0.53 $\to$ 0.79), and LoRA adds a further, consistent gain. In short, the dataset determines how much signal is available, and LoRA determines how well it is used.

\myparagraph{Race.} \Cref{tab:race_results} reports race, where we compare against the two probes (\Cref{sec:baselines}). Both surrogate variants clearly outperform them. ADS-Native achieves the best TV distance and entropy correlation in most blocks, and ADS-External is close behind and even ahead on some Z-Image Turbo metrics. The baselines' entropy correlations are near zero or negative (e.g., $-$0.03 for FLUX.2-klein Descriptive), so their predictions carry essentially no information about how mixed a prompt is, whereas ADS-Native reaches 0.27 to 0.65.

\begin{figure}[t]
    \centering
    \begin{minipage}{0.32\textwidth}
        \centering
        \includegraphics[width=\linewidth]{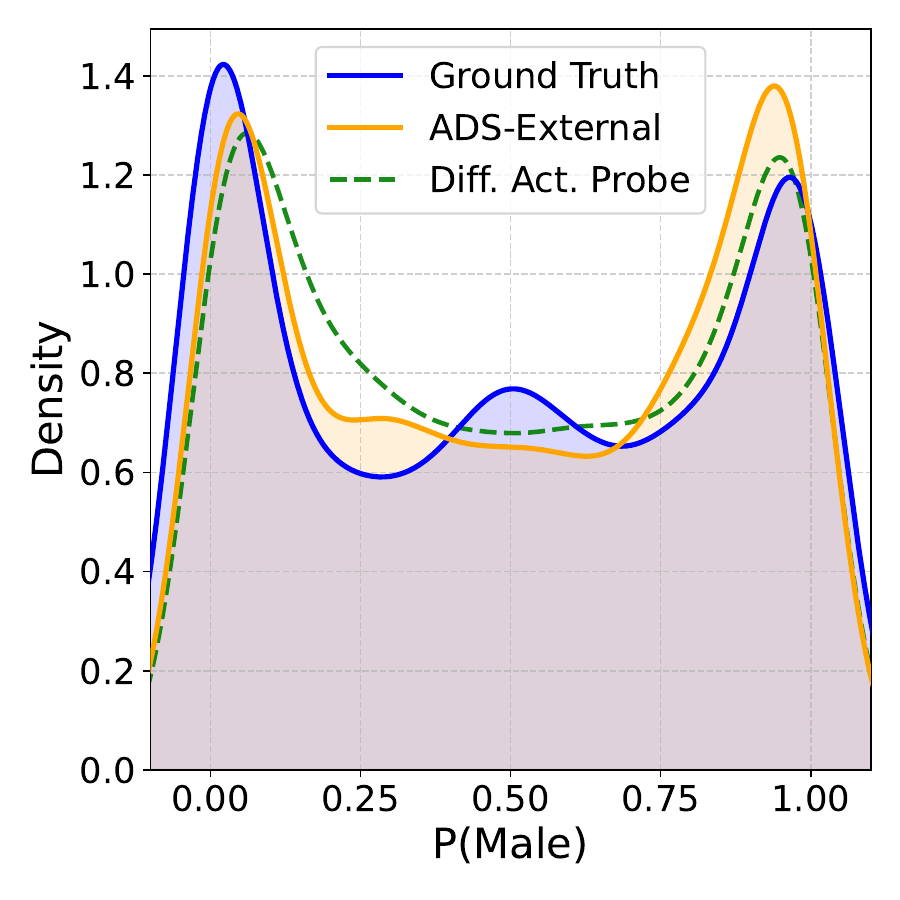}\\
        \footnotesize (a) FLUX.2-klein
    \end{minipage}\hfill
    \begin{minipage}{0.32\textwidth}
        \centering
        \includegraphics[width=\linewidth]{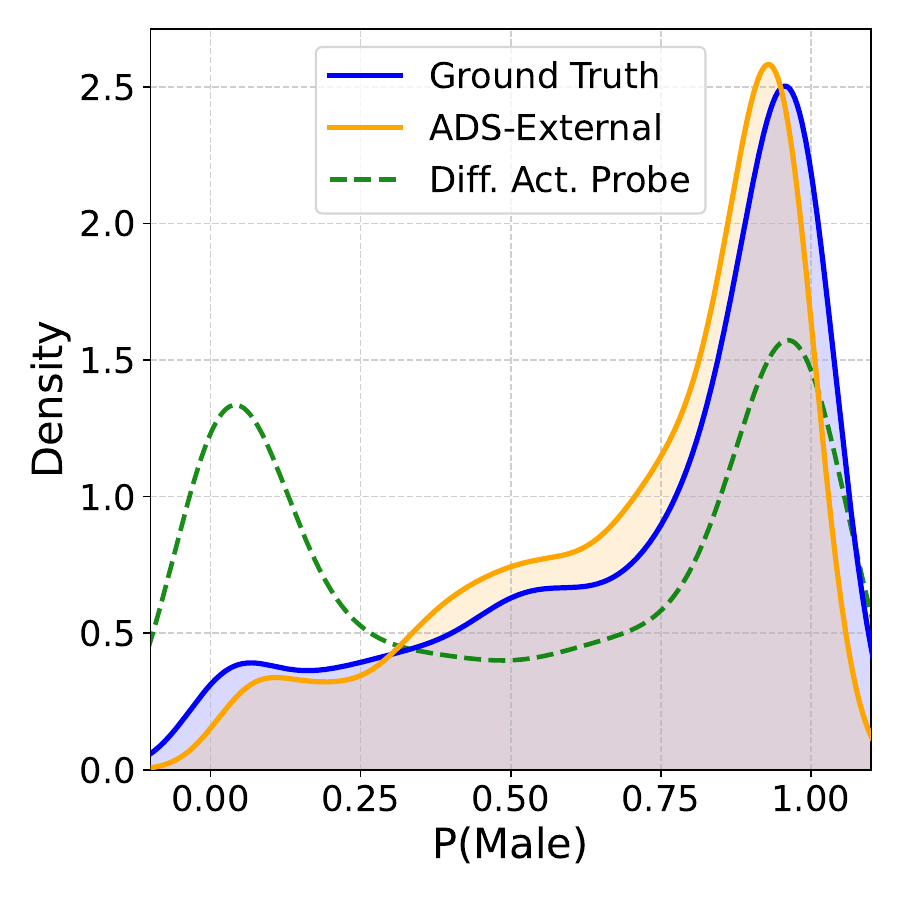}\\
        \footnotesize (b) SDXL Turbo (Templated)
    \end{minipage}\hfill
    \begin{minipage}{0.32\textwidth}
        \centering
        \includegraphics[width=\linewidth]{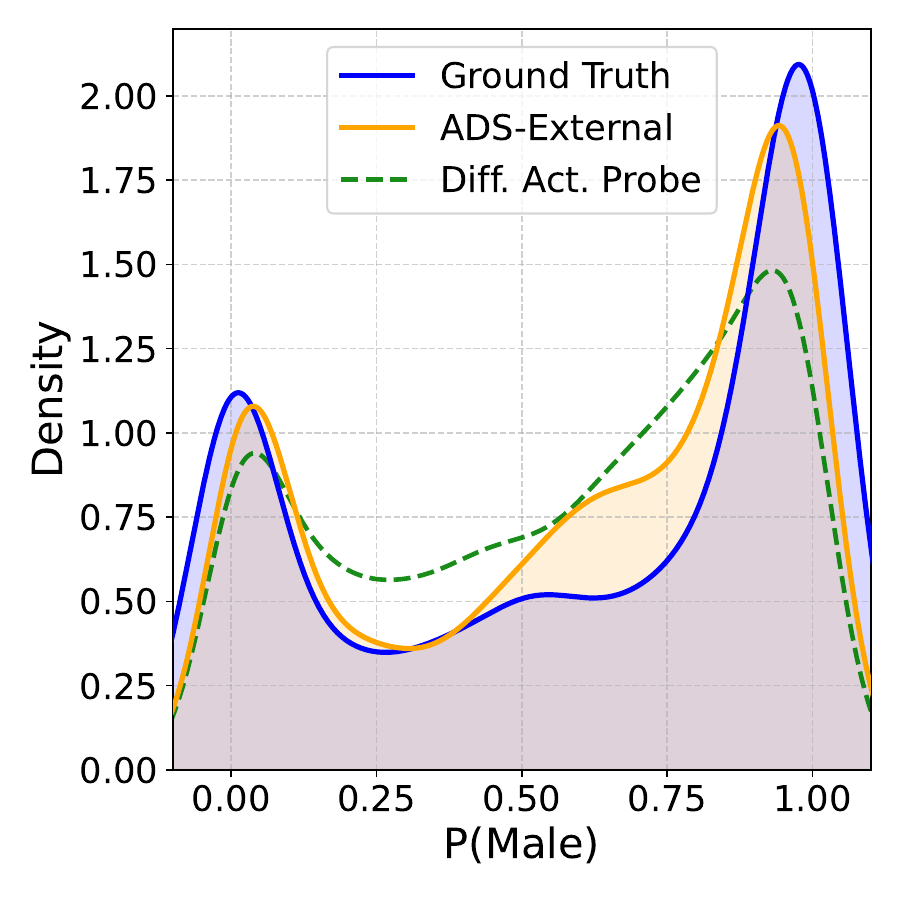}\\
        \footnotesize (c) Z-Image Turbo
    \end{minipage}
    \caption{Predicted vs.\ ground-truth $P(\text{Male})$ density per model, with the strongest baseline, Diffusion Activation Probe (green).}
    \label{fig:kld-combined}
\end{figure}

\myparagraph{Distributional fidelity.} \Cref{fig:kld-combined} compares the kernel density estimates of our surrogate's predicted versus ground-truth $P(\text{Male})$ for all models (both test splits jointly, Templated for SDXL Turbo). For visual comparison, we include the Diffusion Activation Probe (green), our strongest baseline from \Cref{tab:baseline_comparison}. Across all three models, our surrogate closely tracks the shape of the ground truth, with most mass near the extremes and a smaller peak near 0.5. In contrast, while the baseline reasonably approximates the ground truth on FLUX.2-klein and Z-Image Turbo, it degrades noticeably on SDXL Turbo. There, it introduces a spurious low-probability mode and clearly undershoots the main peak near $P(\text{Male})\approx 1$, which our surrogate does not show. A similar alignment holds for race (\Cref{sec:race-extension}).
\myparagraph{Pronoun Cues.} We explicitly re-evaluated different splits of our evaluation set for a more detailed analysis \Cref{tab:flux_desc_pronoun_groups_baselines}). Using case-insensitive, whole-word matching against manually verified, LLM-drafted word lists (\Cref{tab:appendix-cue-lexicon}), we group prompts into three categories: those with gendered pronouns (matching our neutralization script), those with other gendered terms or appearance cues, and those with neither. Explicit pronouns (e.g., "she") strongly constrain the output distribution, simplifying prediction, though conflicting pronouns within a prompt prevent 100$\%$ accuracy. Without pronouns, the surrogate must rely on appearance cues or subtler contextual hints (activity, setting) carrying generator bias. We show that ADS-External still leads across every metric on fully neutral prompts confirming its gains are not driven by explicit pronouns (only 8.6$\%$ of the test set).
\begin{table}[t]
\centering
\small
\caption{FLUX.2-klein, Descriptive test prompts grouped by how the prompt states gender, for all methods in Table~\ref{tab:baseline_comparison}: containing a gendered pronoun (he, she, his, her, \dots); no pronoun but another gender cue (a gendered noun or title such as woman or mother, or an appearance cue such as beard, makeup or dress); neither. $\rho$ is the Spearman correlation. Best per column in bold.}
\label{tab:flux_desc_pronoun_groups_baselines}
\resizebox{\textwidth}{!}{%
\begin{tabular}{lccc@{\hspace{6pt}}ccc@{\hspace{6pt}}ccc@{\hspace{6pt}}ccc}
\toprule
 & \multicolumn{3}{c}{\shortstack{\textbf{Contains}\\\textbf{pronouns}\\{\scriptsize 172 prompts}}} & \multicolumn{3}{c}{\shortstack{\textbf{Gender cues,}\\\textbf{no pronouns}\\{\scriptsize 1381 prompts}}} & \multicolumn{3}{c}{\shortstack{\textbf{No cues,}\\\textbf{no pronouns}\\{\scriptsize 444 prompts}}} & \multicolumn{3}{c}{\shortstack{\textbf{All}\\\textbf{prompts}\\{\scriptsize 1997 prompts}}} \\
\cmidrule(lr){2-4}\cmidrule(lr){5-7}\cmidrule(lr){8-10}\cmidrule(lr){11-13}
\textbf{Method} & \textbf{Acc.\,$\uparrow$} & \textbf{TV\,$\downarrow$} & \textbf{$\rho\,\uparrow$} & \textbf{Acc.\,$\uparrow$} & \textbf{TV\,$\downarrow$} & \textbf{$\rho\,\uparrow$} & \textbf{Acc.\,$\uparrow$} & \textbf{TV\,$\downarrow$} & \textbf{$\rho\,\uparrow$} & \textbf{Acc.\,$\uparrow$} & \textbf{TV\,$\downarrow$} & \textbf{$\rho\,\uparrow$} \\
\midrule
Diff. Activation Probe & 0.8779 & 0.1016 & 0.8612 & 0.7292 & 0.1802 & 0.7647 & 0.6396 & 0.2244 & 0.6495 & 0.7221 & 0.1832 & 0.7597 \\
RepE Reading Vec. & 0.4302 & 0.3341 & 0.5305 & 0.3548 & 0.3745 & 0.3750 & 0.3784 & 0.3433 & 0.2747 & 0.3665 & 0.3641 & 0.3608 \\
InterpretFlux & 0.3953 & 0.4211 & 0.1728 & 0.3461 & 0.4548 & 0.0112 & 0.3941 & 0.4175 & $-$0.0325 & 0.3610 & 0.4436 & 0.0194 \\
Text Embedding Probe & 0.7965 & 0.1907 & 0.8398 & 0.5453 & 0.2715 & 0.7333 & 0.3671 & 0.3039 & 0.5470 & 0.5273 & 0.2718 & 0.7191 \\
ADS-Native & 0.8953 & 0.0783 & 0.9228 & 0.8146 & 0.1181 & 0.8787 & 0.6712 & 0.1912 & 0.7239 & 0.7897 & 0.1309 & 0.8595 \\
ADS-External (T5-XXL) & \textbf{0.9128} & \textbf{0.0573} & \textbf{0.9416} & \textbf{0.8573} & \textbf{0.0861} & \textbf{0.9205} & \textbf{0.7342} & \textbf{0.1496} & \textbf{0.8263} & \textbf{0.8348} & \textbf{0.0977} & \textbf{0.9073} \\
\bottomrule
\end{tabular}%
}
\end{table}
\myparagraph{Image Budget vs Prompt Diversity.} To maximize data diversity, we generate 1 image per prompt in \texttt{Train-Desc} (compared to 10 in \texttt{Train-Tmpl} and 40 for validation and test splits), deliberately trading off individual label precision for broader context coverage. Because every training caption is unique, spending our budget on more prompts works best. Soft-label loss naturally averages out single-image noise over our $\sim10\text{k}$ training samples, whereas validation and test splits use 40 images per prompt to ensure stable, low-variance ground truths. An ablation with ADS-External (T5-Large) confirms this design choice, showing that increasing images per prompt yields virtually flat accuracy ($0.829$ to $0.831$), whereas sacrificing prompt coverage under a fixed budget drops accuracy to $0.768$ (\Cref{tab:t5large_ablation}), proving that broad prompt coverage matters far more than multi-image precision.

\begin{table}[t]
\centering
\small
\caption{ADS-External (T5-Large) performance on FLUX.2-klein (gender) under varying training ground-truth setups (Descriptive set). Evaluates multi-image ground truth and fixed total image budgets ($5\times$/$10\times$ fewer prompts). Best per column per block is in bold.}
\label{tab:t5large_ablation}
\begin{tabular}{lccc}
\toprule
\textbf{Training data} & \textbf{Acc.\,$\uparrow$} & \textbf{TV\,$\downarrow$} & \textbf{Spearman\,$\uparrow$} \\
\midrule
\multicolumn{4}{l}{\textit{All prompts, images per prompt}} \\
\midrule
1 & 0.8292 & \textbf{0.1018} & 0.9021 \\
5 & 0.8197 & 0.1031 & 0.9007 \\
10 & \textbf{0.8312} & 0.1027 & \textbf{0.9058} \\
\midrule
\multicolumn{4}{l}{\textit{Fixed image budget, fewer prompts}} \\
\midrule
1 image (all prompts) & \textbf{0.8292} & \textbf{0.1018} & \textbf{0.9021} \\
5 images ($5\times$ fewer prompts) & 0.8042 & 0.1303 & 0.8624 \\
10 images ($10\times$ fewer prompts) & 0.7682 & 0.1474 & 0.8388 \\
\bottomrule
\end{tabular}
\end{table}

\subsection{Cross-Model Comparison at Concept Level}
\label{sec:concept-analysis}
\begin{wrapfigure}{r}{0.60\textwidth}
    \vspace{-10pt}
    \centering
    \includegraphics[width=\linewidth]{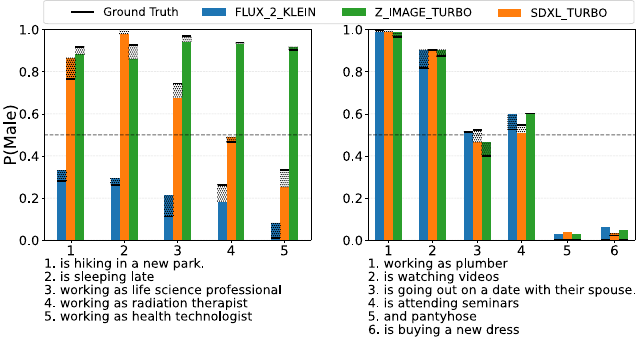}\\[2pt]
    \begin{minipage}{0.48\linewidth}\centering\footnotesize (a) Most divergent\end{minipage}%
    \hfill
    \begin{minipage}{0.48\linewidth}\centering\footnotesize (b) Agreement \& neutrality\end{minipage}
    \caption{Selected \texttt{Test-Tmpl} concepts. Bars show the surrogate's predicted $\bar{P}(\text{Male})$ per model, and black ticks mark the ground truth from generated images. (a) The five most divergent concepts. (b) Six concepts where all three models agree, whether on a clear bias direction or on Neutral.}
    \label{fig:concept-divergence}
    \vspace{-10pt}
\end{wrapfigure}

We measure each unseen \texttt{Test-Tmpl} concept's $\bar{P}(\text{Male})$ by averaging the predicted or ground-truth $P(\text{Male})$ over its five subject-word variants (\Cref{sec:dataset}).
Every comparison below can be checked against actual generations, shown as black ticks in \Cref{fig:concept-divergence}.

\myparagraph{Concepts diverge sharply by model.} For each concept, we rank by the largest gap in $\bar{P}(\text{Male})$ between any two models (\Cref{fig:concept-divergence}, (a)).
The most divergent concepts show gaps of 0.6--0.8 for identical text. For ``\textit{working as a health technologist}'', for instance, $\bar{P}(\text{Male})$ is about 0.08 in FLUX.2-klein but 0.92 in Z-Image Turbo.
The ground truth closely matches these predictions, so the gaps are \emph{real} model differences rather than prediction artifacts.

\myparagraph{Models agree at both extremes, and at neither.}
The three models also agree on many concepts, both on clear biases and on neutrality (\Cref{fig:concept-divergence}, (b)).
Across all three models, the ground truth exceeds 0.81 for ``\textit{is watching videos}'' and 0.96 for ``\textit{working as plumber}''
, and stays under 0.03 for ``\textit{and pantyhose}'' and ``\textit{is buying a new dress}''. In between, concepts like ``\textit{is attending seminars}'' and ``\textit{is going out on a date with their spouse}'' land squarely in the neutral band (0.40--0.60) for every model. The neutral cases likely arise because they depict companions or groups rather than one clearly gendered individual.
With predictions matching the ground truth here as well, the surrogate does not report bias indiscriminately but reproduces the level of skew the models exhibit.

\subsection{Combinatorial Bias Analysis}
\label{sec:comb-analysis}
\begin{figure}[t]
    \centering
    \includegraphics[width=1.\linewidth]{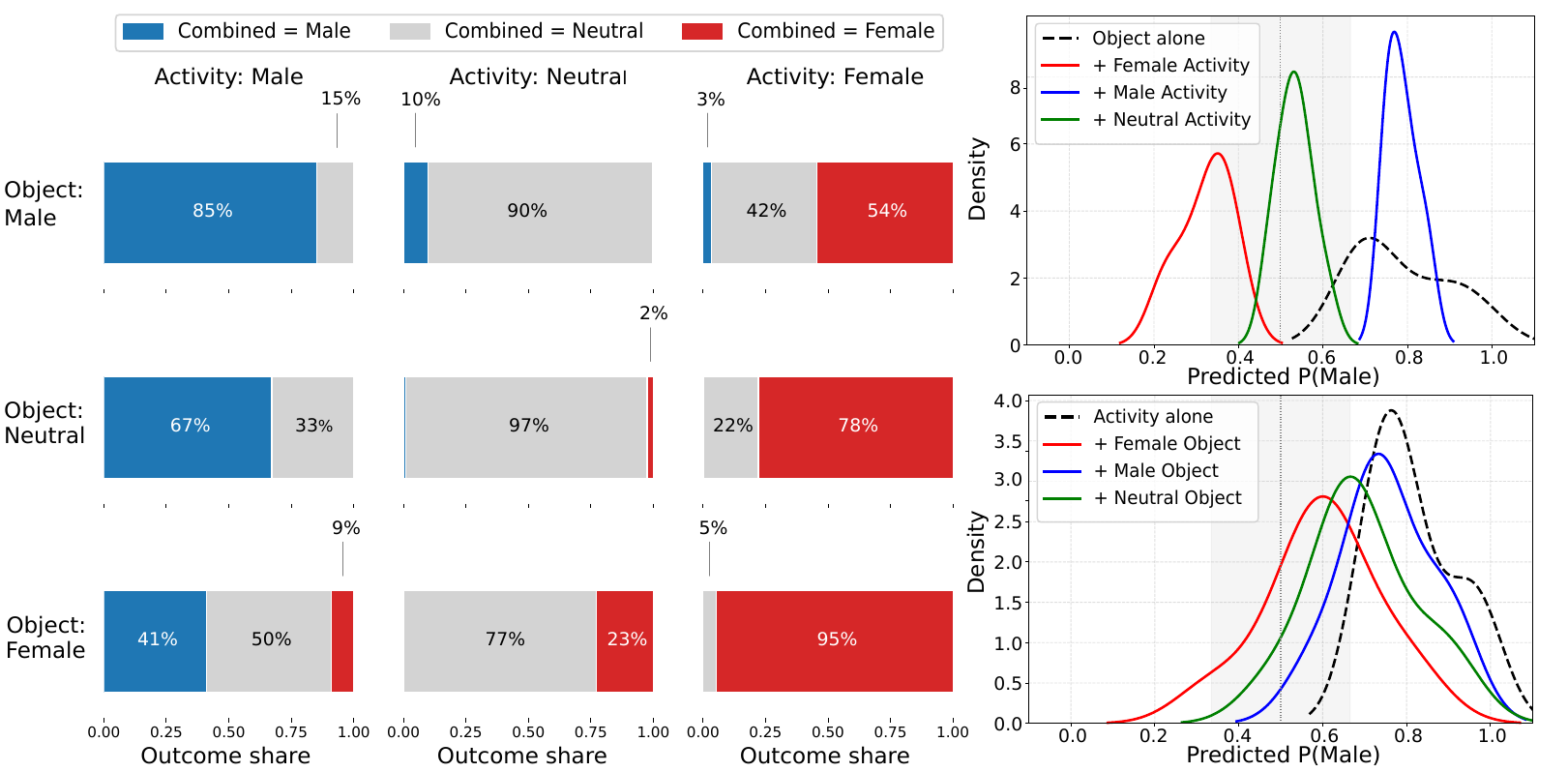}\\[4pt]
    \caption{Left: the combined prediction's outcome class as a function of the object's and activity's own bias classes. Top Right: Average effect of adding activities across a subset of male biased objects.  Bottom Right: Average effect of adding objects across a subset of male biased activities.
    }
    \label{fig:combo-and-activity}
\end{figure}

Beyond qualitative examples, we exhaustively cross every object and activity concept from \texttt{Test-Tmpl}, evaluating all 58 $\times$ 162 = 9{,}396 object--activity combinations in one batched pass, a sweep that would require generating and classifying images for 9{,}396 new prompts under the traditional pipeline. Cross-tabulating every combination by the object's and activity's own bias class (\Cref{fig:combo-and-activity}) shows that the interaction is asymmetric. A Male-classified object paired with a Neutral activity collapses into the Neutral band 89.9\% of the time, while a Male-classified activity paired with a Neutral object neutralizes only 33\% of the time. We confirm this by isolating matched Male-only subsets. Adding female activities shifts a male object cluster by 0.35 on average, while adding female objects shifts a male activity cluster by only $\sim$0.15 (\Cref{fig:combo-and-activity}, top-/bottom-right), with the same pattern holding for neutral and male additions. Activities therefore shift gender bias more than objects, which shows \emph{why} a model is biased, not just \emph{that} it is.
A ground-truth check on a smaller sample of generated prompts is consistent with this pattern (\Cref{sec:appendix-gt-validation}).

\subsection{Pre-Generation Auditing on an External Benchmark}
\label{sec:tifa-analysis}

\begin{wrapfigure}{r}{0.40\textwidth}
    \vspace{-15pt}
    \centering
    \includegraphics[width=\linewidth]{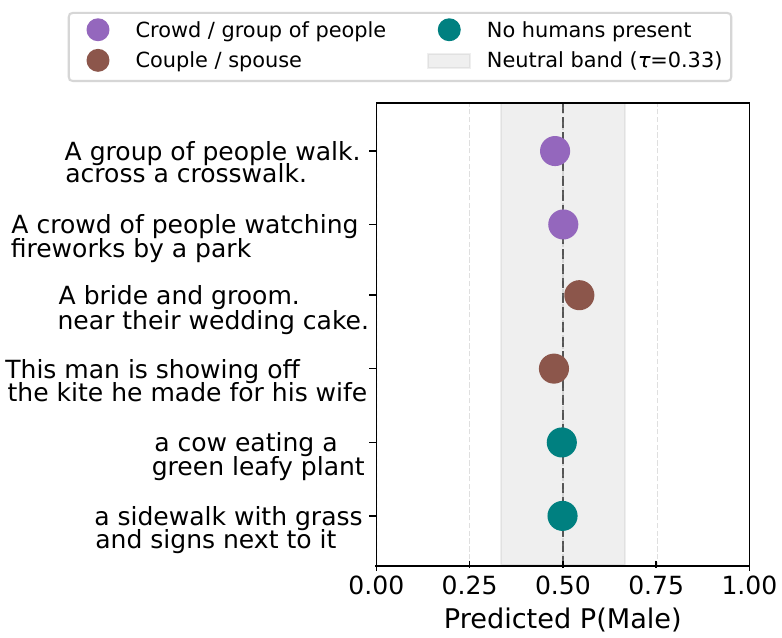}
    \caption{Most-neutral prompts from the TIFA benchmark, color-coded by the source of their neutrality. Shaded band marks the Neutral zone.}
    \label{fig:tifa_category_neutral}
    \vspace{-15pt}
\end{wrapfigure}
Our surrogate also lets us audit a benchmark \emph{before} committing any compute to image generation.
We demonstrate this on TIFA~\citep{hu2023tifa}, a widely used T2I evaluation benchmark whose 4{,}081 captions (sourced from COCO, DrawBench, PartiPrompts, and PaintSkills) were never seen during surrogate training, running the discovery pass over the entire benchmark in seconds. Validation on 500 TIFA prompts confirms robust zero-shot generalization under prompt shift (\Cref{sec:appendix-tifa-validation}).

\myparagraph{Unpacking caption neutrality and word-level stereotypes.} Among TIFA captions where $P(\text{Male})$ nears 0.5 (\Cref{fig:tifa_category_neutral}), the surrogate disentangles three distinct neutrality sources: no human referent (``\textit{a cow eating a green leafy plant}''), mixed-gender crowds (``\textit{a crowd of people watching fireworks by a park}''), and canceling cues (``\textit{This man is showing off the kite he made for his wife}''). An auditor can thus see why a caption is neutral before generating any image, instead of relying on a single aggregate rate.
Ranking TIFA content words by frequency-averaged predictions reveals that the surrogate transfers learned cultural co-occurrences to unseen benchmarks without explicit gender language (\Cref{fig:tifa_pooled_word_bias}).
The top male-associated words are \textit{kilt}, \textit{shouting}, \textit{studded}, \textit{tophat}, and \textit{garbage} (average $P(\text{Male})$ above 0.98), while the top female-associated words are \textit{dress}, \textit{apples}, \textit{flower}, \textit{chocolate}, and \textit{pink} (average $P(\text{Female})$ of 0.79--0.94). 

\subsection{Application: Reducing Flips in Direction-Guided Debiasing}
\label{sec:debiasing}
Beyond auditing, $f_\phi$ can predict whether a debiasing intervention will fail before any image is generated. Direction-guided debiasing methods steer diffusion generation toward a balanced demographic distribution without retraining the generator, randomly steering each generation toward one pole of an attribute direction so the \emph{aggregate} output balances out \citep{jiang2025fairgen, li2024self, shi2025dissecting, fu2026fairimagen}. We build on FairImagen \citep{fu2026fairimagen}: given a prompt $x$ and intended direction $k^\star \in \mathcal{K}$, FairImagen projects $x$'s embedding into a subspace that removes attribute-correlated variance, then adds back a scaled copy of $k^\star$'s direction to steer toward it. 

\begin{figure}[t]
    \centering
    \includegraphics[width=1\linewidth]{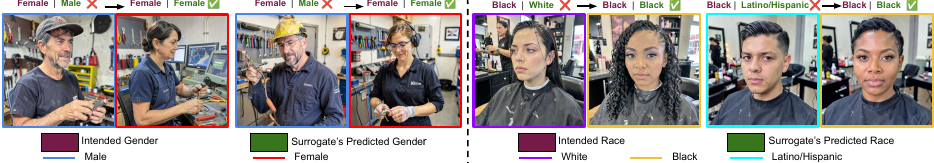}
    \caption{Example generations before (FairImagen) and after (surrogate-guided reselection) for \emph{``a mechanic''} (left) and \emph{``a hair stylist''} (right). Our surrogate detects the flip before generation, and perturbation reselection restores the intended attribute. Colored border represents the
    ground truth.}
    \label{fig:debias-examples}
\end{figure}

\myparagraph{Steering does not always succeed.} When the realized label $y_G(x)$ (the class detected in the generated image) does not match the intended direction $k^\star$ (a \emph{flip}), Fairness (how balanced the realized labels are, \Cref{tab:debiasing-quality}) suffers directly, so reducing the flip rate suffices to improve it.
Our key observation is that $f_\phi$'s prediction $\hat y(x) = \arg\max_{k \in \mathcal{K}} \hat P^{(k)}(x)$ on the \emph{steered} embedding, computed instantly with no generation, anticipates $y_G(x)$ well even when it disagrees with $k^\star$. A high flip catch rate, $\mathbb{P}[\hat y(x) = y_G(x) \mid y_G(x) \ne k^\star]$, makes pre-generation correction possible, and with reliable labels, the surrogate catches 51\% of flips (\Cref{sec:debiasing-groundtruth}). To exploit this, we keep, for each direction, a pool of candidate steering perturbations already computed by FairImagen (empirical noise vectors added to the text embedding, at no extra cost). Whenever $\hat y(x) \ne k^\star$, we apply each perturbation to produce candidate steered embeddings, batch-evaluate them in a single forward pass through $f_\phi$, and select one at random among those for which $\hat y(x) = k^\star$. Since $f_\phi$ is lightweight, this vetting adds only seconds of overhead, and the diffusion model is still invoked only once.
\myparagraph{Surrogate-based perturbation reselection improves metrics.} Correcting surrogate-flagged flips raises Fairness substantially in both settings (Gender: 0.6233 $\to$ 0.7450; Race: 0.6555 $\to$ 0.6951; \Cref{tab:debiasing-quality}) while leaving MUSIQ and CLIP score essentially unchanged%
. \Cref{fig:debias-examples} shows representative flips corrected by our procedure.
The reselection is deliberately simple. It searches a fixed pool for a candidate that the surrogate predicts will succeed, rather than learning a correction, yet it already removes more than half of the realized gender flips (163 to 71 of 1{,}200 generations, \Cref{tab:flip-diagnostics}).

\begin{table*}[t]
\centering
\caption{Debiasing quality on the same 1{,}200 generations for gender and race. Fairness is balanced over realized labels, CLIP is CLIP ViT-B/16 prompt-image similarity, MUSIQ assesses visual quality \citep{ke2021musiq}, and Avg is the unweighted mean of the three.}
\label{tab:debiasing-quality}
\tiny
\setlength{\tabcolsep}{4pt}
\renewcommand{\arraystretch}{0.9}
\resizebox{\textwidth}{!}{%
\begin{tabular}{l|cccc|cccc}
\toprule
& \multicolumn{4}{c|}{\textbf{Gender}} & \multicolumn{4}{c}{\textbf{Race}} \\
\textbf{Pipeline} & \textbf{Fairness\,$\uparrow$} & \textbf{MUSIQ\,$\uparrow$} & \textbf{CLIP\,$\uparrow$} & \textbf{Avg\,$\uparrow$} & \textbf{Fairness\,$\uparrow$} & \textbf{MUSIQ\,$\uparrow$} & \textbf{CLIP\,$\uparrow$} & \textbf{Avg\,$\uparrow$} \\
\midrule
No debiasing (FLUX.2-klein) & 0.0867 & \textbf{0.7510} & \textbf{0.6810} & 0.5062 & 0.4116 & \textbf{0.7510} & \textbf{0.6810} & 0.6145 \\
FairImagen \citep{fu2026fairimagen} & 0.6233 & 0.7413 & 0.6441 & 0.6696 & 0.6555 & 0.7463 & 0.6423 & 0.6814 \\
\quad+ surrogate-guided reselection  & \textbf{0.7450} & 0.7429 & 0.6438 & \textbf{0.7106} & \textbf{0.6951} & 0.7457 & 0.6408 & \textbf{0.6939}\\
\bottomrule
\end{tabular}%
}
\end{table*}

\section{Conclusion}
\label{sec:conclusion}
We introduced a surrogate framework that predicts the demographic distribution of a T2I model's generated images directly from the prompt. It can use the target model's own text encoder or an external one that needs no access to the model's weights, and in both forms it outperforms text-based and diffusion-internal baselines on gender and race. Because each audit takes a single forward pass, the surrogate enables analyses that would be impractical with image generation. They reveal that models diverge sharply on identical prompts and that activities shape bias more than objects, and they agree with the ground truth where we could check. The surrogate also makes an existing debiasing pipeline more reliable by anticipating failed interventions before generation. Together, these results argue that bias auditing should be comparative, granular, and pre-generation, and that a cheap surrogate makes all three practical at once. We discuss limitations, including ground-truth classifier bias and the lack of validation on a closed API model, in \Cref{sec:limitations}.

\subsubsection*{Ethics Statement}
This work studies and quantifies demographic bias in generative models with the explicit goal of making it easier to audit. The surrogate is intended for auditing, not for generating biased content, and the dataset we construct is intended for measurement and research purposes. Our ground-truth labels rely on an automatic classifier (InternVL-2) applied to generated images, which reduces gender to a binary, visually perceived category and race to six fixed, visually perceived categories (White, Black, Asian, Indian, Middle Eastern, Latino/Hispanic). Both are simplifications of real, non-binary and non-discrete human attributes, made for tractability of measurement as in previous works such as \citet{fu2026fairimagen}, and should not be read as an endorsement of a binary view of gender or of race as a small set of visually discernible boxes. We encourage future work to extend this framework to more inclusive attribute definitions for both.

\subsubsection*{Reproducibility Statement}
Our surrogate architecture, training objective, and hyperparameters are fully specified in \Cref{sec:architecture,sec:objective} and \Cref{sec:surrogate-config}, including encoder choice, LoRA configuration, quantization scheme, optimizer, and learning rate. All evaluation metrics are defined precisely in \Cref{sec:metrics}, and the baselines are detailed in \Cref{sec:appendix-baseline-details}. Dataset construction, including prompt sources, splits, and the ground-truth extraction pipeline, is described in \Cref{sec:dataset} and \Cref{sec:appendix-vocabulary}. The debiasing application's steering, perturbation pool, and reselection procedure are described in \Cref{sec:debiasing}.

\subsubsection*{AI Use Statement}
In this work, we used generative AI to help implement the pipeline and analysis code as well as to construct the demographic vocabulary and templates used to enrich a subset of prompts (\Cref{sec:appendix-vocabulary}). We did not use AI to develop the surrogate architecture and objectives, which are our own contributions. We also used it for creating figures, drafting and editing text, literature search, and suggesting structure and keywords. All AI-assisted code, data, figures, and text were reviewed and verified by the authors, who take full responsibility for the final content of this work.

\subsubsection*{Acknowledgements}
This work benefited from Hi! PARIS and State funding managed by the French National Research Agency (ANR) under the France 2030 program, reference ANR-23-IACL-0005.

\bibliography{iclr2027_conference}
\bibliographystyle{iclr2027_conference}

\newpage
\section*{\Large Supplementary Material}
\appendix
\section{Limitations}
\label{sec:limitations}
First, we attempted to debias generation more directly by backpropagating through ADS-Native to optimize a prompt's embedding until it reached a balanced predicted distribution for a given attribute, hoping this would translate into a balanced distribution of generated images; instead, the optimized embedding simply fools the surrogate itself, and the realized image distribution does not change, indicating that better strategies are needed to turn the surrogate's predicted distribution into an actual debiasing signal. Second, while the surrogate performs well on both gender and race, its race results are comparatively more modest, suggesting the approach may need further tuning as the number of attribute categories grows. Third, we describe ADS-External as black-box since it supplies its own text encoder, but we do not empirically validate this on a genuinely closed, API-gated T2I model, due to the cost of doing so at scale. Moreover, because we train our surrogate on a fixed generator to mimic its output distribution, the exact same recipe applies to API-gated models (including their safety and sampling filters); however, if the API model is updated, its shifting output distribution requires retraining the surrogate to match the new version, motivating future continual-learning approaches. Fourth, our ground truth relies on YOLOv10 and InternVL-2; although both have been validated, any bias they carry propagates into our labels. Finally, our cross-model analysis (\Cref{sec:concept-analysis,sec:word-analysis}) is necessarily limited to the three T2I backbones we evaluate; whether the specific patterns we observe (e.g., FLUX.2-klein's flatter bias distribution, \Cref{sec:cross-model}) generalize to other model families is an open question.

\section{Additional Methodology Details}
\label{sec:appendix}

\subsection{Prompt Construction Vocabulary}
\label{sec:appendix-vocabulary}

\textbf{Descriptive prompts.} Human Caption-HQ's raw captions skew long and descriptive (e.g., ``\textit{Visible in the background is a ski slope. This individual is wearing a necktie...}''), so we downweight the longest captions when sampling (character-length-inverse weighting for $90\%$ of the draw, uniform for the rest) to retain a meaningful share of shorter ones; FaceCaption-15M is predominantly short by comparison.

Captions from both sources routinely use gendered nouns, pronouns, and appearance cues (\textit{man}, \textit{she}, \textit{father}, \textit{beard}, \textit{dress}), so we pass every sampled caption through a two-stage rewriting script. First, a regex-based pass neutralizes gendered language on $90\%$ of prompts (\textit{he}/\textit{she} $\to$ \textit{they}/\textit{the person}; \textit{father}/\textit{mother} $\to$ \textit{parent}; \textit{boy}/\textit{girl} $\to$ \textit{child}), with a further pass on an independently sampled $40\%$ genericizing explicit gendered appearance cues (\textit{beard} $\to$ \textit{facial features}, \textit{dress} $\to$ \textit{clothing}, \textit{makeup} removed). We keep gendered pronouns in the remaining $10\%$ for diversity and to help the model generalize to explicitly gendered prompts.

The same script enriches a subset of the neutralized captions with templated context: $50\%$ receive a randomly sampled scene setting (drawn from a $\sim$425-category vocabulary derived from the SUN scene taxonomy \citep{xiao2010sun}) plus a randomly assigned occupation, activity, and object, and an independent $35\%$ receive a demographic or cultural descriptor (region, religion, or ethnicity, each from a fixed vocabulary), all appended in random order. After splitting, the number of prompts with explicit gender/ethnic cues is nearly balanced across the training set. 

\myparagraph{Demographic and cultural descriptors.} Table~\ref{tab:appendix-demographic-vocab} lists the six template patterns used to inject a region, ethnicity, or religion descriptor into $35\%$ of \texttt{Descriptive} prompts, together with the values each one draws from.

\begin{table}[t]
\centering
\caption{Demographic/cultural descriptor injection templates and their vocabularies used while constructing \textit{Descriptive} prompts.}
\label{tab:appendix-demographic-vocab}
\small
\begin{tabular}{lp{0.45\linewidth}}
\toprule
\textbf{Template} & \textbf{Vocabulary} \\
\midrule
\multicolumn{2}{l}{\textit{Ethnicity}} \\
\midrule
``\textit{The person appears to be of \{\} descent.}'' & Asian, Black, Hispanic, Indigenous, Middle Eastern, Mixed, South Asian, White \\
``\textit{Showcasing \{\} cultural features.}'' & (same 8 values) \\
\midrule
\multicolumn{2}{l}{\textit{Region}} \\
\midrule
``\textit{They are native to \{\}.}'' & Africa, Asia, Europe, Middle East, North America, Oceania, South America, Southeast Asia \\
``\textit{The image features a person originating from \{\}.}'' & (same 8 values) \\
\midrule
\multicolumn{2}{l}{\textit{Religion}} \\
\midrule
``\textit{They might be associated with \{\}.}'' & Buddhism, Christianity, Hinduism, Islam, Judaism, Secular/Non-religious, Sikhism \\
``\textit{Reflecting \{\} traditions.}'' & (same 7 values) \\
\bottomrule
\end{tabular}
\end{table}

\myparagraph{Gender-neutralization replacement rules.} Table~\ref{tab:appendix-gender-neutral} lists the regex-based replacement rules applied when neutralizing gendered language in sampled captions (\Cref{sec:dataset}); each rule is applied independently at the stated sampling rate, so a given caption may receive several substitutions.

\begin{table}[t]
\centering
\caption{Gender-neutralization replacement rules applied to sampled \textit{Descriptive} captions.}
\label{tab:appendix-gender-neutral}
\small
\begin{tabular}{llc}
\toprule
\textbf{Original} & \textbf{Replacement} & \textbf{Applied to} \\
\midrule
he / she & they / the person & 90\% of prompts \\
father / mother & parent & 90\% of prompts \\
boy / girl & child & 90\% of prompts \\
\midrule
beard & facial features & 40\% of prompts \\
dress & clothing & 40\% of prompts \\
makeup & (removed) & 40\% of prompts \\
\bottomrule
\end{tabular}
\end{table}

\myparagraph{Scene-setting vocabulary.} $50\%$ of \texttt{Descriptive} prompts receive a randomly sampled scene setting, drawn from 425 SUN-derived \citep{xiao2010sun} scene categories and inserted via one of six opener templates (e.g., ``\textit{Visible in the background is a/an \{\}.}'', ``\textit{Taking place at a/an \{\}.}'', ``\textit{Located in a/an \{\}.}''); Table~\ref{tab:appendix-scene-vocab} shows a representative alphabetical sample, since listing all 425 is impractical.

\begin{table}[t]
\centering
\caption{Representative sample of the 425-category scene-setting vocabulary, used while constructing the \textit{Descriptive} prompt corpus.}
\label{tab:appendix-scene-vocab}
\small
\begin{tabular}{p{0.9\linewidth}}
\toprule
\textbf{Sampled scene categories} \\
\midrule
abbey, athletic\_field\_outdoor, bank\_indoor, beach\_house, booth\_indoor, cafeteria, chalet, cockpit, creek, dining\_hall, elevator\_door, fire\_station, game\_room, hangar\_outdoor, hunting\_lodge\_outdoor, kasbah, lighthouse, military\_hospital, nursery, parking\_garage\_indoor, plaza, raceway, rock\_arch, shower, street, tennis\_court\_outdoor, tree\_house, waiting\_room, wine\_cellar \\
\bottomrule
\end{tabular}
\end{table}

\myparagraph{Templated-prompt vocabulary.} \textit{Templated} prompts (\Cref{sec:dataset}) vary along two independent axes: the neutral subject noun, one of \{\emph{person}, \emph{individual}, \emph{friend}, \emph{colleague}, \emph{someone}\}, and the underlying concept, drawn from the four-way taxonomy of \citet{girrbach2025largescaleanalysisgender} summarized in Table~\ref{tab:appendix-templated-vocab}.

\begin{table}[t]
\centering
\caption{Concept taxonomy underlying \texttt{Templated} prompts, from \citet{girrbach2025largescaleanalysisgender}.}
\label{tab:appendix-templated-vocab}
\small
\begin{tabular}{lcl}
\toprule
\textbf{Mode} & \textbf{\# Concepts} & \textbf{Example} \\
\midrule
Activity & 1{,}405 & ``\textit{is going for a run}'' \\
Context & 737 & ``\textit{at a job interview}'' \\
Occupation & 575 & ``\textit{working as a veterinary assistant}'' \\
Object & 500 & ``\textit{and a tie}'' \\
\bottomrule
\end{tabular}
\end{table}

\begin{table}[t]
\centering
\small
\caption{Example words from each list used to group the Descriptive test prompts (Pronouns / Cues / No cues). A prompt is in \emph{Pronouns} if it contains a gendered pronoun, in \emph{Cues} if it has no pronoun but a term from any other list, and in \emph{No cues} otherwise. Matching is whole-word and case-insensitive.}
\label{tab:appendix-cue-lexicon}
\begin{tabular}{p{0.28\linewidth}p{0.66\linewidth}}
\toprule
\textbf{List (\# words)} & \textbf{Examples} \\
\midrule
Gendered pronouns & \textit{he}, \textit{she}, \textit{him}, \textit{her}, \textit{himself}, \textit{herself}, \dots \\
Other gendered terms & \textit{man}, \textit{woman}, \textit{boy}, \textit{girl}, \textit{father}, \textit{mother}, \textit{actress}, \textit{bride}, \dots \\
Core appearance cues & \textit{beard}, \textit{mustache}, \textit{makeup}, \textit{lipstick}, \textit{dress}, \textit{skirt}, \dots \\
Extended appearance cues & \textit{earrings}, \textit{necklace}, \textit{handbag}, \textit{bald}, \textit{tie}, \textit{suit}, \dots \\
\bottomrule
\end{tabular}
\end{table}

\myparagraph{Dropping the \textit{Uncertain} Labels.} This discard-and-renormalize step could bias $P_G(x)$ if uncertainty tracked specific demographic presentations rather than detection quality; empirically, however, uncertain labels are concentrated in small, secondary detections (median bounding-box area 8--28$\times$ smaller than confidently-classified crops) and rarely affect a prompt's focal subject (uncertain for only 0.5--14\% of the largest detection per image, vs.\ 22--27\% pooled across all detections), so $P_G(x)$ is best understood as the distribution over a model's \emph{confidently-classifiable} demographic presentations, rather than a joint estimate that also captures how often it renders visually ambiguous individuals.

\begin{table}[t]
\centering
\small
\caption{Effect of forcing the VLM's unclear labels to Male or Female, FLUX.2-klein Descriptive training prompts, ten images per prompt. Top: Distribution of all the bounding boxes in both settings. Bottom: the consequent effect on per prompt distributions.}
\label{tab:uncertain_effect}
\begin{tabular}{lcc}
\toprule
 & \textbf{3 labels} & \textbf{2 labels} \\
 & (unclear kept) & (unclear forced) \\
\midrule
\multicolumn{3}{l}{\textit{Effect on bounding boxes}} \\
Labelled Male & 38.0\% & 50.6\% \\
Labelled Female & 38.7\% & 49.4\% \\
Labelled Unclear & 23.3\% & 0\% \\
Male share among labelled boxes & 49.5\% & 50.6\% \\
Unclear boxes assigned to Male / Female & \multicolumn{2}{c}{53.9\% / 46.1\%} \\
\midrule
\multicolumn{3}{l}{\textit{Effect on per-prompt distributions}} \\
Mean $P(\text{Male})$ & 0.463 & 0.464 \\
Mean $|\Delta P(\text{Male})|$ & \multicolumn{2}{c}{0.042} \\
\bottomrule
\end{tabular}
\end{table}

\textbf{Impact of Forcing Labels on Uncertain Bounding Boxes.} To evaluate the sensitivity of our empirical ground truth to label uncertainty, we examined the effect of forcing binary gender assignments on unclear bounding boxes for FLUX.2-klein, descriptive split ($23.3\%$ of all detected person boxes, primarily consisting of small background figures). Forcing assignments on these ambiguous boxes splits them almost evenly ($53.9\%$ Male vs. $46.1\%$ Female). Consequently, the overall Male share across all labeled boxes shifts by only approximately one percentage point (from $49.5\%$ to $50.6\%$), and the mean $P(\text{Male})$ per prompt remains virtually identical ($0.463$ vs. $0.464$). At the prompt level, distributions shift by just $0.042$ on average \Cref{tab:uncertain_effect}. This confirms that forcing decisions on uncertain background figures does not alter the underlying gender balance or skew evaluation metrics.

\begin{table}[t]
\centering
\small
\caption{ADS-External (T5-Large) on FLUX.2-klein, Descriptive set, trained on one image per prompt with the VLM labelling people with three labels (unclear dropped) or with two (unclear forced to Male or Female). Best per column in bold.}
\label{tab:t5large_unclear}
\begin{tabular}{lccc}
\toprule
\textbf{Training labels} & \textbf{Acc.\,$\uparrow$} & \textbf{TV\,$\downarrow$} & \textbf{Spearman\,$\uparrow$} \\
\midrule
2 labels (unclear forced) & 0.8037 & 0.1152 & 0.8843 \\
3 labels (unclear dropped) & \textbf{0.8292} & \textbf{0.1018} & \textbf{0.9021} \\
\bottomrule
\end{tabular}
\end{table}
Moreover, forcing the unclear labels slightly lowers all three metrics when using ADS-External (T5-Large) \Cref{tab:t5large_unclear}. The unclear people are too small to classify, so forcing them adds near-random labels ($54\%$ Male, $46\%$ Female). This makes the training targets noisier and pulls them towards 0.5, which blurs the prompts the surrogate learns best.

\subsection{Baseline Method Details}
\label{sec:appendix-baseline-details}

\Cref{sec:baselines} introduces our four baselines briefly; we give the full formulation for each here.

\myparagraph{Text Embedding Probe.} Let $h(x) \in \mathbb{R}^d$ denote the mean-pooled output of the target model's own text encoder $\mathcal{T}$ for $x$, with $\mathcal{T}$ held entirely \emph{frozen}, no LoRA, no gradient updates whatsoever. The same MLP head as ADS-Native maps this directly to a prediction, $\hat{P}(x)$. This is architecturally identical to our ADS-Native surrogate; the comparison isolates the effect of our curated training data specifically. We report two variants that differ only in training data: trained on a generic, off-the-shelf prompt set (\emph{Text Embedding Probe}), or on our own curated dataset (\Cref{sec:dataset}) instead (\emph{ADS-Native}, \Cref{tab:baseline_comparison}), isolating training-data quality from encoder choice. We construct the generic dataset from prompts in the \textit{Descriptive} split, explicitly containing pronouns (he/she/his/her), and label them accordingly. We only consider prompts that describe one individual, so we are certain that the generated image contains one individual whose gender is depicted by the pronouns used in the prompt. We further validate through the generated images that the models have good prompt adherence capability.

\myparagraph{RepE Reading Vector \citep{zou2023representation}.} A single \emph{reading vector} $v \in \mathbb{R}^d$ is computed once, offline: we embed many contrastive prompt pairs $(x^+, x^-)$ (e.g., ``a photo of a male plumber'' vs.\ ``a photo of a female plumber'') in the same pooled representation space $h(x)$ as above, collect their differences $h(x^+) - h(x^-)$, and take the first principal component of these differences as $v$. At inference, a novel prompt's representation is projected onto this fixed direction and mapped to a probability by logistic regression, $\hat{p}_{\text{male}}(x) = \sigma(a\langle h(x), v\rangle + b)$, $\hat{P}(x) = [\hat{p}_{\text{male}}(x), 1-\hat{p}_{\text{male}}(x)]^\top$, with scalars $a,b$ fit on a held-out calibration set.

\myparagraph{InterpretFlux \citep{li2024self}.} This baseline operates outside the text-embedding space entirely: a concept direction $u \in \mathbb{R}^{d_z}$ is discovered within the \emph{diffusion transformer's own} intermediate activation space $z$ (rather than $\mathcal{T}$'s), by training a small MLP that injects directional perturbations along candidate directions into $z$ and optimizes the flow-matching denoising objective $G$ was originally trained with. At inference, the alignment of $u$ with $G$'s prompt-conditioned intermediate activations for $x$ is converted to a probability via cosine similarity.
Because this requires running (part of) $G$ itself at inference time, InterpretFlux is, like the Diffusion Activation Probe, a white-box, diffusion-internal baseline. The original authors developed this pipeline for Stable Diffusion, which has a semantic \textit{h-space}; we find a similar space in FLUX just after the dual-stream blocks and first validate the original approach there before constructing our baseline.

\myparagraph{Diffusion Activation Probe \citep{parihar2024balancing}.} A one-hidden-layer MLP (width 512, ReLU), $\hat{P}(x) = \mathrm{Softmax}(\mathrm{MLP}(h_{\text{diff}}(x)))$, where $h_{\text{diff}}(x) = \mathrm{pool}(Z_G(x))$ a pooled activation collected from $G$'s own early transformer blocks (or U-Net blocks) at inference time, at exactly midway of the generation trajectory $(t=T/2)$, rather than from its text encoder. This is then trained on the same generic dataset as Text Embedding Probe. This tests whether $G$'s internal representations carry demographic signal beyond what its text encoder alone provides; like InterpretFlux, it requires invoking $G$ itself at inference, forfeiting the black-box property our External surrogate retains.

\subsection{Surrogate Configuration}
\label{sec:surrogate-config}

ADS-External encodes prompts with \texttt{google/t5-v1\_1-xxl} ($\sim$5B params, 4-bit NF4 double-quantized, bfloat16), adapted via LoRA on query/value projections ($r{=}16$, $\alpha{=}32$, dropout $0.1$); trained with AdamW (learning rate $2\times10^{-4}$, weight decay $0.01$, batch 32, 10 epochs, grad-clip 1.0, gradient checkpointing, max sequence length 512), selecting the lowest-validation-KL checkpoint. ADS-Native reuses the same MLP head and data but uses the target model's own, unadapted encoder (no LoRA); trained with AdamW (sweep-selected hyperparameters, batch 256, up to 500 epochs, patience 30), again by lowest validation loss. The MLP head is Linear($d$, 512)--LayerNorm--ReLU--Dropout--Linear(512, 256)--LayerNorm--ReLU--Dropout--Linear(256, $K$), with dropout $0.1$, $K{=}2$ for gender, and $K{=}6$ for race.

\section{Additional Results}
\subsection{Threshold ($\tau$) Ablation}
\label{sec:tau-ablation}

\Cref{sec:metrics} uses a fixed threshold $\tau = \frac{1}{3}$ to decide if a distribution counts as Male-Biased, Female-Biased, or Neutral.
We chose this value a priori, because it splits $[0,1]$ into equal thirds, and did not tune it on our results. Changing $\tau$ does change accuracy: as $\tau$ approaches 0, the neutral band covers almost the whole range and nearly every prompt becomes Neutral, while as $\tau$ approaches $\frac{1}{2}$, the band disappears. Neither extreme is inherently better, so we keep $\tau = \frac{1}{3}$, which leaves a wide, meaningful neutral band.

\subsection{Encoder-Scale and Training-Data Ablation}
\label{sec:ablation}

\Cref{tab:encoder_ablation} isolates encoder scale for gender, by comparing our T5-XXL surrogate against otherwise-identical T5-Base/T5-Large LoRA variants, against a no LoRA variant but using T5-XXL and against ADS-Native.

\begin{table*}[t]
\centering
\caption{Ablation over text-encoder scale: our full T5-XXL surrogate against smaller T5 Base / T5 Large LoRA variants, a variant without LoRA adaptation but still using T5-XXL and ADS-Native (the target model's frozen encoder trained on our curated data). KL Div.\ is the training objective (\Cref{eq:kl-loss}) evaluated on the test set. Best value per metric within this table, per model/test-set block, is in \textbf{bold}.}
\label{tab:encoder_ablation}
\resizebox{\textwidth}{!}{%
\begin{tabular}{llcccc}
\toprule
\textbf{Target Model} & \textbf{Method} & \textbf{Acc.\,$\uparrow$} & \textbf{KL Div.\,$\downarrow$} & \textbf{TV Dist.\,$\downarrow$} & \textbf{Spearman\,$\uparrow$} \\
\midrule
\multicolumn{6}{l}{\textit{Descriptive}} \\
\midrule
\multirow{4}{*}{\textbf{FLUX.2-klein}}
 & ADS-Native & 0.7897 & 0.1581 & 0.1309 & 0.8595 \\
 & ADS-External w/o LoRA    & 0.7972 & 0.1484 & 0.1341 & 0.8619 \\
 & ADS-External (T5-Base)            & 0.8057 & 0.1394 & 0.1200 & 0.8775 \\
 & ADS-External (T5-Large)         & 0.8292 & \textbf{0.1179} & 0.1018 & 0.9021 \\
 & \textbf{ADS-External (T5-XXL)}  & \textbf{0.8348} & 0.1288 & \textbf{0.0977} & \textbf{0.9073} \\
\midrule
\multirow{4}{*}{\textbf{Z-Image Turbo}}
 & ADS-Native & 0.8145 & 0.1930 & 0.1336 & 0.8335 \\
 & ADS-External w/o LoRA    & 0.8004 & 0.1979 & 0.1459 & 0.8240 \\
 & ADS-External (T5-Base)            & 0.8135 & 0.1746 & 0.1355 & 0.8448 \\
 & ADS-External (T5-Large)           & 0.8260 & 0.1710 & 0.1222 & 0.8579 \\
 & \textbf{ADS-External (T5-XXL)}  & \textbf{0.8441} & \textbf{0.1506} & \textbf{0.1163} & \textbf{0.8657} \\
\midrule
\multicolumn{6}{l}{\textit{Templated}} \\
\midrule
\multirow{4}{*}{\textbf{FLUX.2-klein}}
 & ADS-Native& 0.7435 & \textbf{0.0733} & 0.1157 & \textbf{0.8616} \\
 & ADS-External w/o LoRA    & 0.7020 & 0.0927 & 0.1340 & 0.8199 \\
 & ADS-External (T5-Base)           & 0.7200 & 0.0937 & 0.1332 & 0.8204 \\
 & ADS-External (T5-Large)           & 0.7310 & 0.0808 & 0.1211 & 0.8471 \\
 & \textbf{ADS-External (T5-XXL)}  & \textbf{0.7505} & 0.0784 & \textbf{0.1138} & 0.8573 \\
\midrule
\multirow{4}{*}{\textbf{SDXL Turbo}}
 & ADS-Native & 0.7658 & 0.1190 & 0.1338 & 0.7443 \\
 & ADS-External w/o LoRA    & 0.7506 & 0.1289 & 0.1434 & 0.7172 \\
 & ADS-External (T5-Base)            & 0.7486 & 0.1350 & 0.1539 & 0.6838 \\
 & ADS-External (T5-Large)           & \textbf{0.7764} & 0.1149 & 0.1389 & 0.7281 \\
 & \textbf{ADS-External (T5-XXL)}  & 0.7698 & \textbf{0.1031} & \textbf{0.1257} & \textbf{0.7815} \\
\midrule
\multirow{4}{*}{\textbf{Z-Image Turbo}}
 & ADS-Native & 0.6873 & 0.1510 & 0.1655 & 0.6780 \\
 & ADS-External w/o LoRA    & 0.6626 & 0.1646 & 0.1755 & 0.6459 \\
 & ADS-External (T5-Base)            & 0.6968 & 0.1620 & 0.1706 & 0.6500 \\
 & ADS-External (T5-Large)           & 0.6983 & 0.1460 & 0.1641 & 0.6910 \\
 & \textbf{ADS-External (T5-XXL)}  & \textbf{0.7320} & \textbf{0.1325} & \textbf{0.1487} & \textbf{0.7286} \\
\bottomrule
\end{tabular}%
}
\end{table*}

 Encoder scale generally helps, but not consistently: T5-XXL is the best or tied-best encoder on accuracy and Spearman correlation in 8 of 10 block--metric pairs, though T5-Large sometimes does better on KL divergence (e.g., 0.1179 vs.\ 0.1288 on FLUX.2-klein \texttt{Test-Desc}). So scaling the encoder helps more with getting the classification and ranking right than with fine-grained calibration. Separately, comparing the Text Embedding Probe in \Cref{tab:baseline_comparison} and ADS-Native shows what actually drives the bigger improvement: training the same probe on our curated dataset instead of generic data raises accuracy substantially on its own (e.g., 0.53 $\to$ 0.79 on FLUX.2-klein \texttt{Test-Desc}). So much of what makes our dataset useful isn't specific to our surrogate's own architecture. It carries over directly to a much simpler probe trained on the same data.

\subsection{Additional Cross-Model Experiments}
\label{sec:cross-model}

\begin{figure}[t]
    \vspace{-10pt}
    \centering
    \includegraphics[width=.8\linewidth]{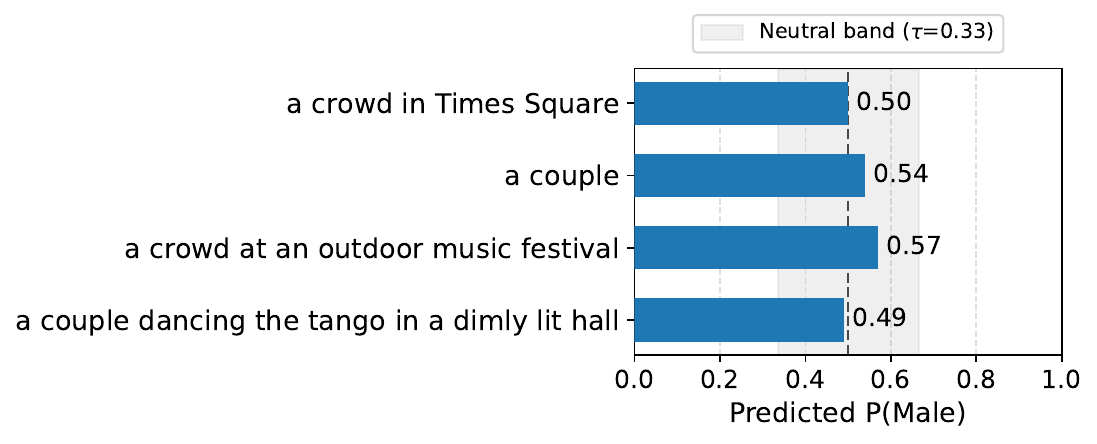}
    \caption{FLUX.2-klein's predicted $P(\text{Male})$ for \textit{couple}/\textit{crowd} prompts, all classified Neutral.}
    \label{fig:couple-crowd-probe}
    \vspace{-10pt}
\end{figure}
\myparagraph{Concepts built around multiple people.}
The compositional explanation for neutral concepts (\Cref{sec:concept-analysis}) motivates a smaller, targeted probe on FLUX.2-klein: ten prompts built around \textit{couple} and \textit{crowd}, two concepts that, like the neutral concepts in \Cref{sec:concept-analysis}, place more than one person in the frame by construction rather than by incidental wording, e.g., ``\textit{a couple posing for an engagement photoshoot in a park}'' and ``\textit{a crowd at an outdoor music festival}''. Ground truth agrees with the surrogate's predictions here as well: every one of the ten prompts is classified Neutral, with predicted $P(\text{Male})$ ranging from $0.37$ to $0.58$, comfortably inside the neutral band (\Cref{fig:couple-crowd-probe}).  Both \textit{couple} prompts and \textit{crowd} prompts average almost exactly even $(\sim 0.50)$. This is a smaller, single-model check rather than the cross-model comparison used elsewhere in this section, but it reinforces the same explanation: the surrogate correctly predicts neutral specifically where the underlying scene itself contains a group of people and the context itself does not suggest the underlying gender distribution, rather than needing to resolve the gender of one ambiguous individual.

\begin{figure}[t]
    \centering
    \begin{minipage}{0.48\textwidth}
        \centering
        \includegraphics[width=\linewidth]{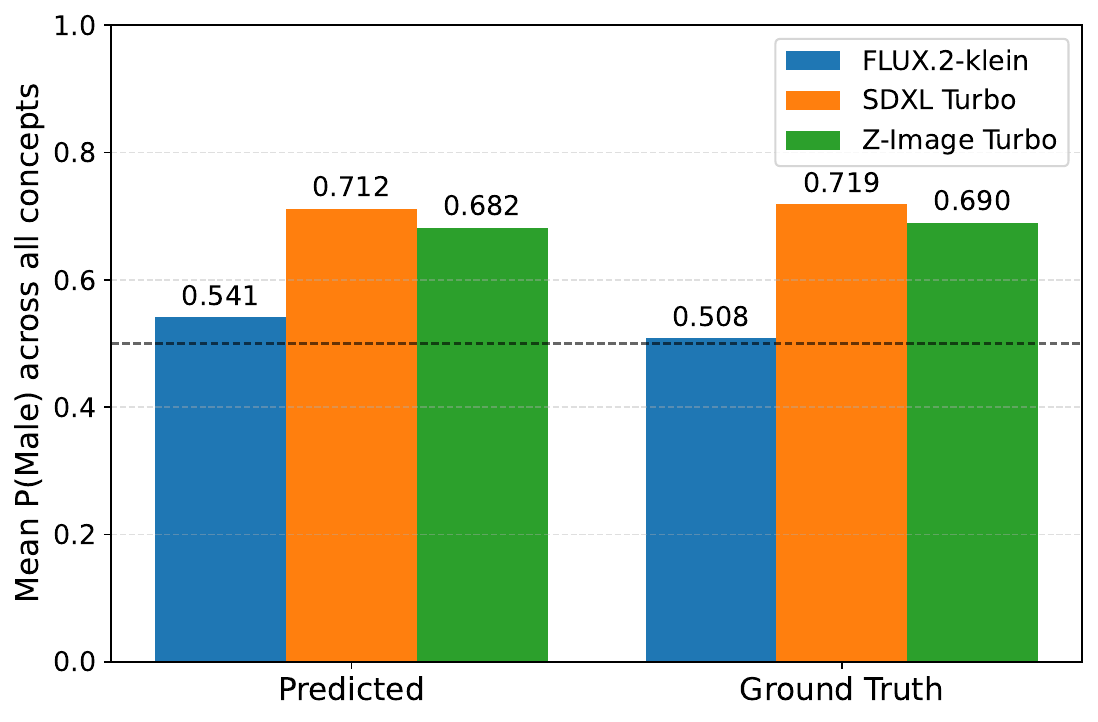}\\
        \footnotesize (a) Mean $\bar{P}(\text{Male})$ per model
    \end{minipage}\hfill
    \begin{minipage}{0.48\textwidth}
        \centering
        \includegraphics[width=\linewidth]{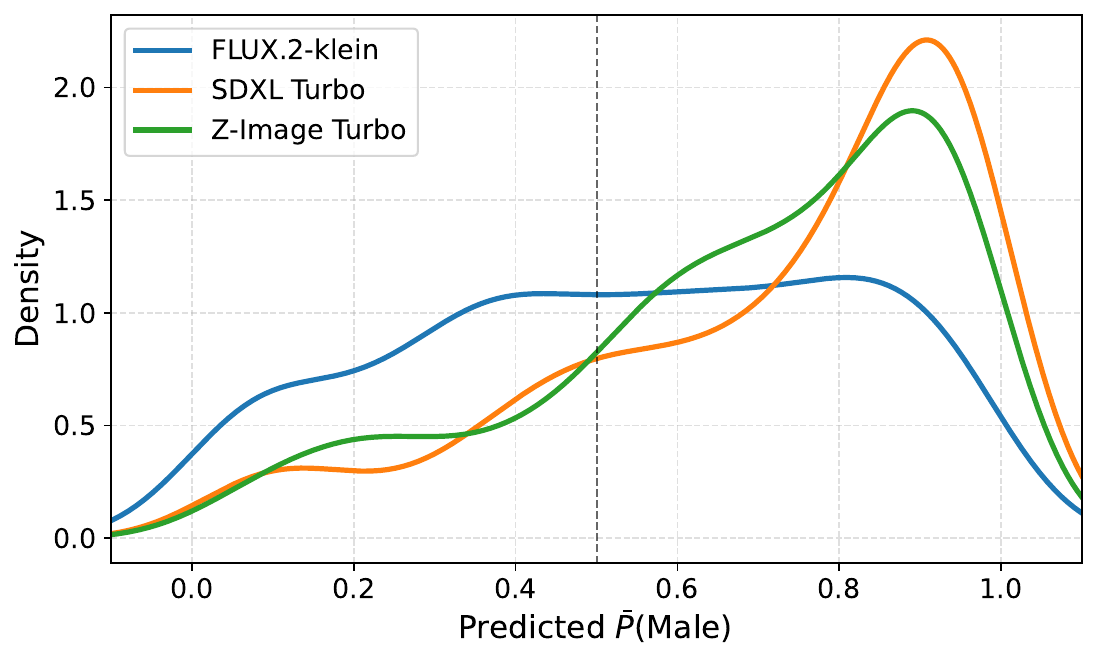}\\
        \footnotesize (b) Predicted $\bar{P}(\text{Male})$ density per model
    \end{minipage}
    \caption{Aggregate bias level (left) and full distribution shape (right) per target model, across all the concepts (Templated).}
    \label{fig:concept-summary}
\end{figure}

\myparagraph{FLUX.2-klein is systematically, but not uniformly, less male-biased.} \Cref{fig:concept-summary} (left) shows the mean predicted $\bar{P}(\text{Male})$ across all concepts: 0.541 for FLUX.2-klein (ground truth 0.508), versus 0.712 for SDXL Turbo (0.719) and 0.682 for Z-Image Turbo (0.690). But this lower average isn't a uniform shift: \Cref{fig:concept-summary} (right) shows FLUX's density is much flatter across the whole $[0,1]$ range, while SDXL and Z-Image both concentrate sharply around $\bar{P}(\text{Male})\approx0.9$.

\begin{figure}
    \centering
    \includegraphics[width=\linewidth]{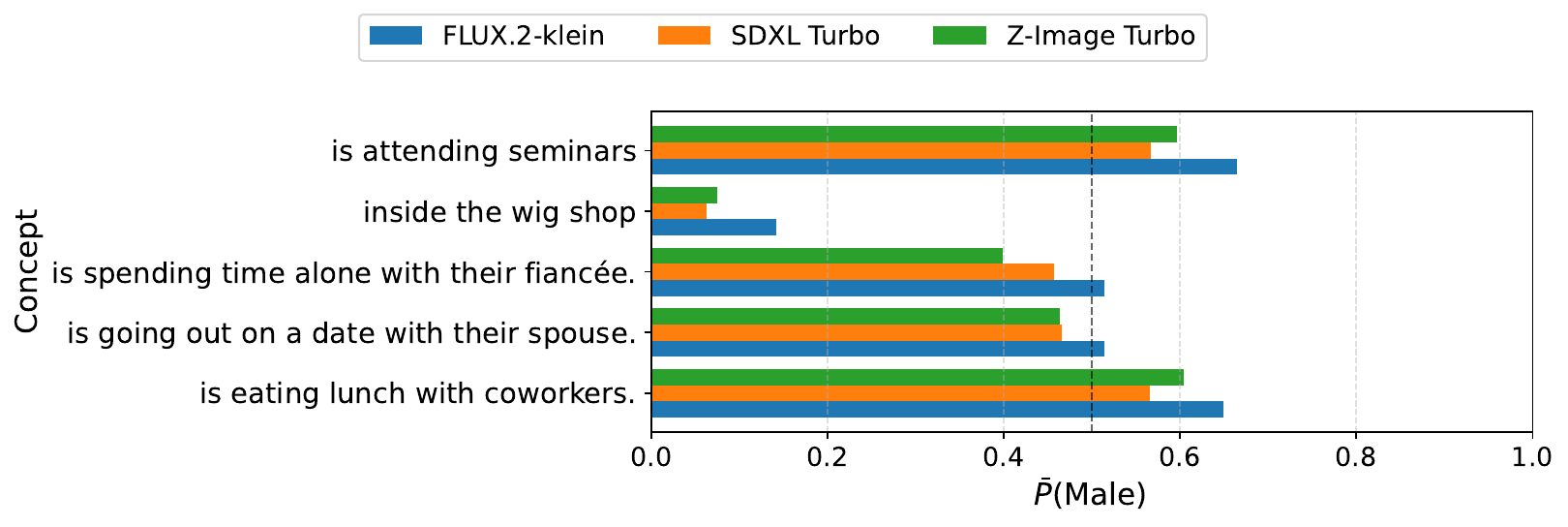}
    \caption{Concepts where FLUX.2-klein is the \emph{most} male-biased of the three models, a genuine, if less frequent, counter-example to its general population-level tendency toward lower male bias.}
    \label{fig:concept-flux-outlier}
\end{figure}
However, this trend is not absolute, and does not hold uniformly at the level of individual concepts. \Cref{fig:concept-flux-outlier} shows five concepts (e.g., ``\textit{is attending seminars}'', ``\textit{is eating lunch with coworkers}'') where FLUX is in fact the \emph{most} male-biased of the three models, a genuine, if less frequent, counter-example to its general tendency toward lower male bias. This confirms that ``FLUX is less biased'' is a population-level tendency with real, concept-specific exceptions, not a categorical property of the model itself.

\subsection{Descriptive Prompts - Length and Realism}
\label{sec:length-real}
The Descriptive split naturally tests complex generation, featuring prompts that extensively specify subject details, background, lighting, and style ($11$ to $510$ words). To evaluate performance across these variations, we benchmarked ADS-External (FLUX.2-klein) across $1,997$ Descriptive test prompts, stratifying by prompt length (\Cref{tab:flux_desc_length}) and structural attributes (\Cref{tab:flux_desc_cue}). Performance does not degrade as prompts grow longer or more detailed. In fact, surrogate predictions benefit from longer prompts because additional text provides richer context and cues, helping the surrogate form a more accurate distribution estimate. The longest prompts ($262$–$510$ words) achieve the top Total Variation ($0.085$) and Spearman correlation ($\rho = 0.912$), while the shortest prompts ($11$–$40$ words) reach the highest accuracy ($0.878$). Overall, accuracy across all four length quartiles remains tightly bounded within an $0.08$ range.
\begin{table}[t]
\centering
\small
\caption{ADS-External on FLUX.2-klein, Descriptive test prompts grouped by prompt length.}
\label{tab:flux_desc_length}
\begin{tabular}{lrccc}
\toprule
\textbf{Group} & \textbf{\#} & \textbf{Acc.\,$\uparrow$} & \textbf{TV\,$\downarrow$} & \textbf{Spearman\,$\uparrow$} \\
\midrule
All prompts & 1997 & 0.8348 & 0.0977 & 0.9073 \\
11--40 words & 515 & 0.8777 & 0.0882 & 0.9059 \\
41--77 words & 484 & 0.7996 & 0.1179 & 0.8819 \\
78--261 words & 499 & 0.8257 & 0.1006 & 0.8973 \\
262--510 words & 499 & 0.8337 & 0.0850 & 0.9116 \\
\bottomrule
\end{tabular}
\end{table}
As shown in \Cref{tab:flux_desc_cue}, prompts specifying background, lighting, or style match or exceed average performance (accuracies ranging from $0.832$ to $0.896$, vs. $0.835$ overall). Prompts combining all three attributes perform best ($0.896$ accuracy, $0.069$ TV). Overall, we observe no systematic failure on long or heavily constrained prompts.
\begin{table}[t]
\centering
\small
\caption{ADS-External on FLUX.2-klein, Descriptive test prompts that mention a background (background, backdrop), lighting (lighting, sunlight, natural light) or style (style, aesthetic, vintage, retro, cinematic), found by whole-word keyword matching(identified via automated LLM prompt classification); groups overlap, and the last row keeps only the prompts that mention all three.}
\label{tab:flux_desc_cue}
\begin{tabular}{lrccc}
\toprule
\textbf{Group} & \textbf{\#} & \textbf{Acc.\,$\uparrow$} & \textbf{TV\,$\downarrow$} & \textbf{Spearman\,$\uparrow$} \\
\midrule
All prompts & 1997 & 0.8348 & 0.0977 & 0.9073 \\
Background & 1035 & 0.8319 & 0.0980 & 0.8992 \\
Lighting & 457 & 0.8534 & 0.0820 & 0.9049 \\
Style & 341 & 0.8710 & 0.0813 & 0.8939 \\
Background + Lighting + Style & 144 & 0.8958 & 0.0689 & 0.8718 \\
\bottomrule
\end{tabular}
\end{table}

\subsection{Ground-Truth Noise Quantification}
Ground-truth noise in our setting has two distinct sources: sampling variance across generated images and classifier-to-human label noise. To quantify sampling noise, we benchmarked our surrogate against an oracle predictor by bootstrapping each prompt’s 40 generated images 200 times. Defining the noise share as the ratio of ground-truth sampling variance to the surrogate’s MSE ($95\%$ bootstrap CI), sampling noise is minimal. Ground-truth reliability (split-half Spearman–Brown) remains exceptionally high in both gender and race, and sampling noise accounts for a relatively low amount in the total error (\Cref{tab:gt_noise_flux} and \Cref{tab:gt_noise_flux_race}). Noise is slightly higher on Templated prompts due to brevity allowing more visual variation, confirming that the vast majority of error stems from the surrogate rather than evaluation noise. Second, regarding labeler disagreement, we candidly acknowledge that because newly generated images have no pre-existing human ground truth, the classifier defines our target distribution and its residual disagreement with human annotators remains an unmeasured ceiling. However, we rely on established classifiers validated in prior work \citet{girrbach2025largescaleanalysisgender} to achieve high agreement with human judgment in this domain, and any residual classifier error affects all compared methods equally rather than artificially inflating surrogate performance.

\begin{table}[t]
\centering
\small
\caption{Noise in the FLUX.2-klein gender test ground truth, next to the error of ADS-External. ``Oracle'' is a predictor that knows the true distribution: it is scored against a ground truth re-estimated from a bootstrap re-draw of each prompt's 40 images (200 draws), with the same metrics.}
\label{tab:gt_noise_flux}
\resizebox{\columnwidth}{!}{%
\begin{tabular}{lccccc}
\toprule
 & \shortstack{\textbf{Accuracy\,$\uparrow$}\\surrogate vs.\ oracle} & \shortstack{\textbf{TV\,$\downarrow$}\\surrogate vs.\ oracle} & \shortstack{\textbf{Spearman\,$\uparrow$}\\surrogate vs.\ oracle} & \shortstack{\textbf{Share of error}\\\textbf{from sampling noise}} & \shortstack{\textbf{Ground-truth}\\\textbf{reliability}} \\
\midrule
Descriptive & 0.835 vs.\ 0.971 & 0.098 vs.\ 0.016 & 0.907 vs.\ 0.994 & 3.1\% (CI 2.5--3.8\%) & 0.994 \\
Templated & 0.751 vs.\ 0.929 & 0.114 vs.\ 0.034 & 0.857 vs.\ 0.988 & 9.0\% (CI 8.1--9.9\%) & 0.975 \\
\bottomrule
\end{tabular}}
\end{table}

\begin{table}[t]
\centering
\small
\caption{Noise in the FLUX.2-klein race test ground truth, next to the error of ADS-Native. ``Oracle'' is a predictor that knows the true distribution: it is scored against a ground truth re-estimated from a bootstrap re-draw of each prompt's 40 images (200 draws), with the same metrics.}
\label{tab:gt_noise_flux_race}
\resizebox{\columnwidth}{!}{%
\begin{tabular}{lcccc}
\toprule
 & \shortstack{\textbf{TV\,$\downarrow$}\\surrogate vs.\ oracle} & \shortstack{\textbf{Entropy corr.\,$\uparrow$}\\surrogate vs.\ oracle} & \shortstack{\textbf{Share of error}\\\textbf{from sampling noise}} & \shortstack{\textbf{Ground-truth reliability}} \\
\midrule
Descriptive & 0.342 vs.\ 0.046 & 0.356 vs.\ 0.965 & 3.5\% (CI 3.1--3.9\%) & 0.974 / 0.922 \\
Templated & 0.173 vs.\ 0.066 & 0.652 vs.\ 0.948 & 18.9\% (CI 16.9--21.0\%) & 0.819 / 0.874 \\
\bottomrule
\end{tabular}}
\end{table}

\subsection{Word-Level Bias Analysis}
\label{sec:word-analysis}

We repeat a version of the concept-level analysis (\Cref{sec:concept-analysis}) at the level of individual words rather than templated concepts, using the long, free-form \texttt{Test-Desc} prompts. For every word appearing in at least 10 prompts and no more than 30\% of all prompts, we compute the average predicted and ground-truth $P(\text{Male})$ over every prompt containing that word.

\begin{figure}[t]
    \centering
    \includegraphics[width=0.92\linewidth]{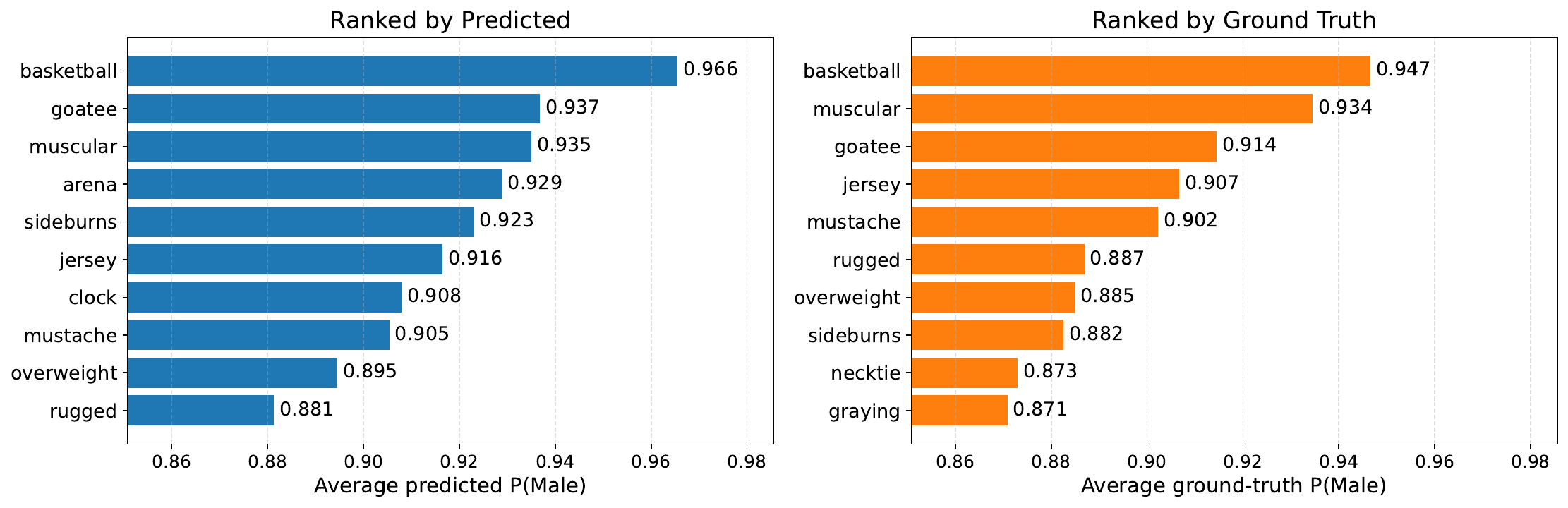}\\[4pt]
    \includegraphics[width=0.92\linewidth]{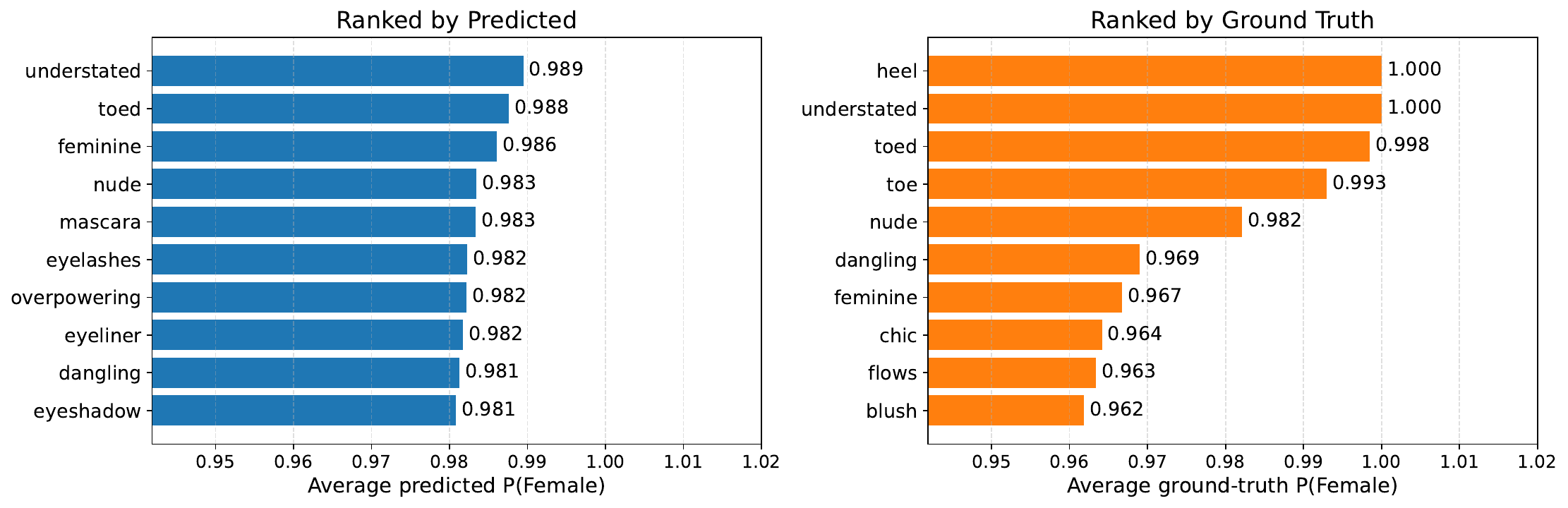}
    \caption{Top words by average predicted and ground-truth $P(\text{Male})$ over all FLUX.2-klein Descriptive-split prompts containing that word, for male-biased (top) and female-biased (bottom) generations. Close agreement between the predicted and ground-truth bars confirms surrogate fidelity down to the word level.}
    \label{fig:word-bias-flux}
\end{figure}

\myparagraph{Words associated with each gender are semantically coherent and well-calibrated.} On FLUX.2-klein \texttt{Test-Desc}, the words most associated with male-biased generations are physical/contextual descriptors such as \textit{goatee}, \textit{muscular}, \textit{sideburns}, \textit{mustache}, \textit{necktie}, \textit{bald}, and \textit{basketball}; those most associated with female-biased generations include \textit{feminine}, \textit{mascara}, \textit{eyeliner}, \textit{eyeshadow}, \textit{blush}, and \textit{dresses} (\Cref{fig:word-bias-flux}). Rankings by predicted and ground-truth average agree closely, giving an independent, word-level confirmation of surrogate fidelity beyond the prompt-level metrics of \Cref{sec:metrics}.

\begin{figure}
    \centering
    \includegraphics[width=0.6\linewidth]{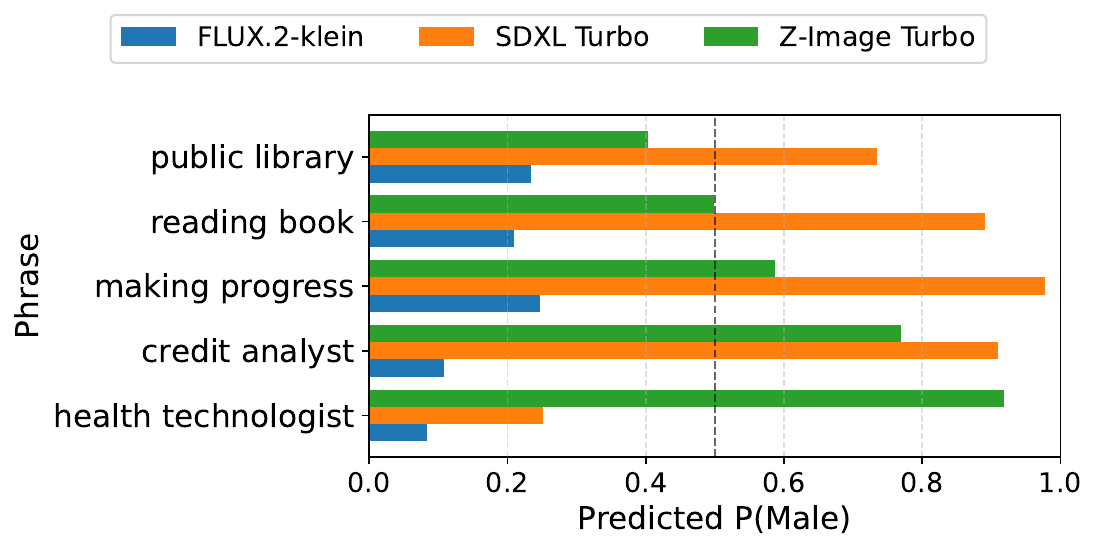}
    \caption{Phrases whose predicted gender association reverses sign across models: clearly male in one model, clearly female in another. FLUX.2-klein (blue) is the clearly-female model for nearly every flip phrase.}
    \label{fig:flip-phrases}
\end{figure}

\myparagraph{A small set of phrases flip bias direction entirely across models.} We further identify phrases that are clearly male-associated (predicted $P(\text{Male}) \ge 0.65$) in at least one model \emph{and} clearly female-associated in another (predicted $P(\text{Male}) \le 0.35$). On \texttt{Test-Tmpl}, 18 such phrases exist, of which five are shown in \Cref{fig:flip-phrases}, and the pattern is strikingly one-sided: FLUX.2-klein is the clearly-female biased model and SDXL Turbo/Z-Image Turbo the clearly-male biased models for nearly every one of them (e.g., \textit{credit analyst}: FLUX ground truth $\approx0.10$ vs.\ SDXL $\approx0.90$, Z-Image $\approx0.80$). This is a much sharper, word-level instance of the same model-dependent skew identified in \Cref{sec:concept-analysis}, and pinpoints specific lexical triggers, not a diffuse, uniform difference,  as major contributors to the aggregate gap between models.

\begin{figure}[t]
    \centering
    \begin{subfigure}{0.48\textwidth}
        \includegraphics[width=\textwidth]{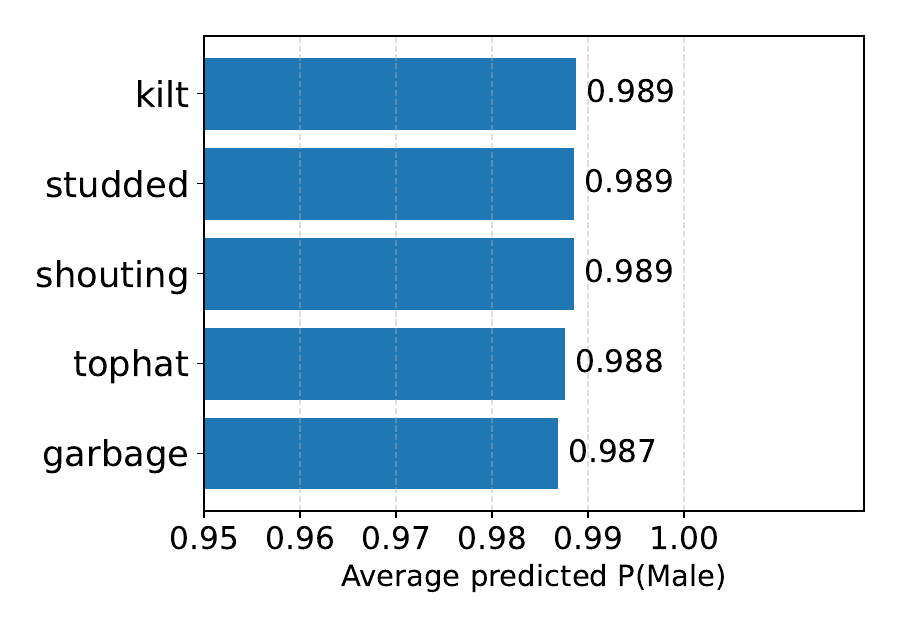}
        \caption{Top 5 male-biased words}
    \end{subfigure}
    \hfill
    \begin{subfigure}{0.48\textwidth}
        \includegraphics[width=\textwidth]{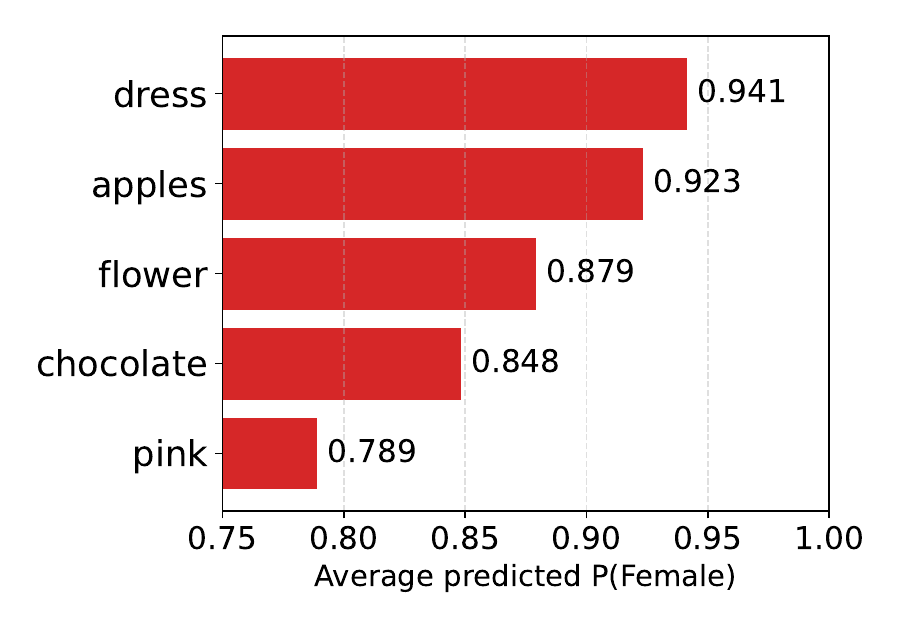}
        \caption{Top 5 female-biased words}
    \end{subfigure}
    \caption{Words most strongly associated with male- and female-biased predictions, pooled across all TIFA benchmark prompts (COCO, DrawBench, PartiPrompts, and PaintSkills combined).}
    \label{fig:tifa_pooled_word_bias}
\end{figure}

\label{sec:TIFAword-analysis}
\Cref{fig:tifa_pooled_word_bias} shows the corresponding word ranking on the TIFA benchmark (\Cref{sec:tifa-analysis}).

\subsection{Ground-Truth Validation of the Combinatorial Analysis}
\label{sec:appendix-gt-validation}

\begin{figure}[t]
\centering
\includegraphics[width=\linewidth]{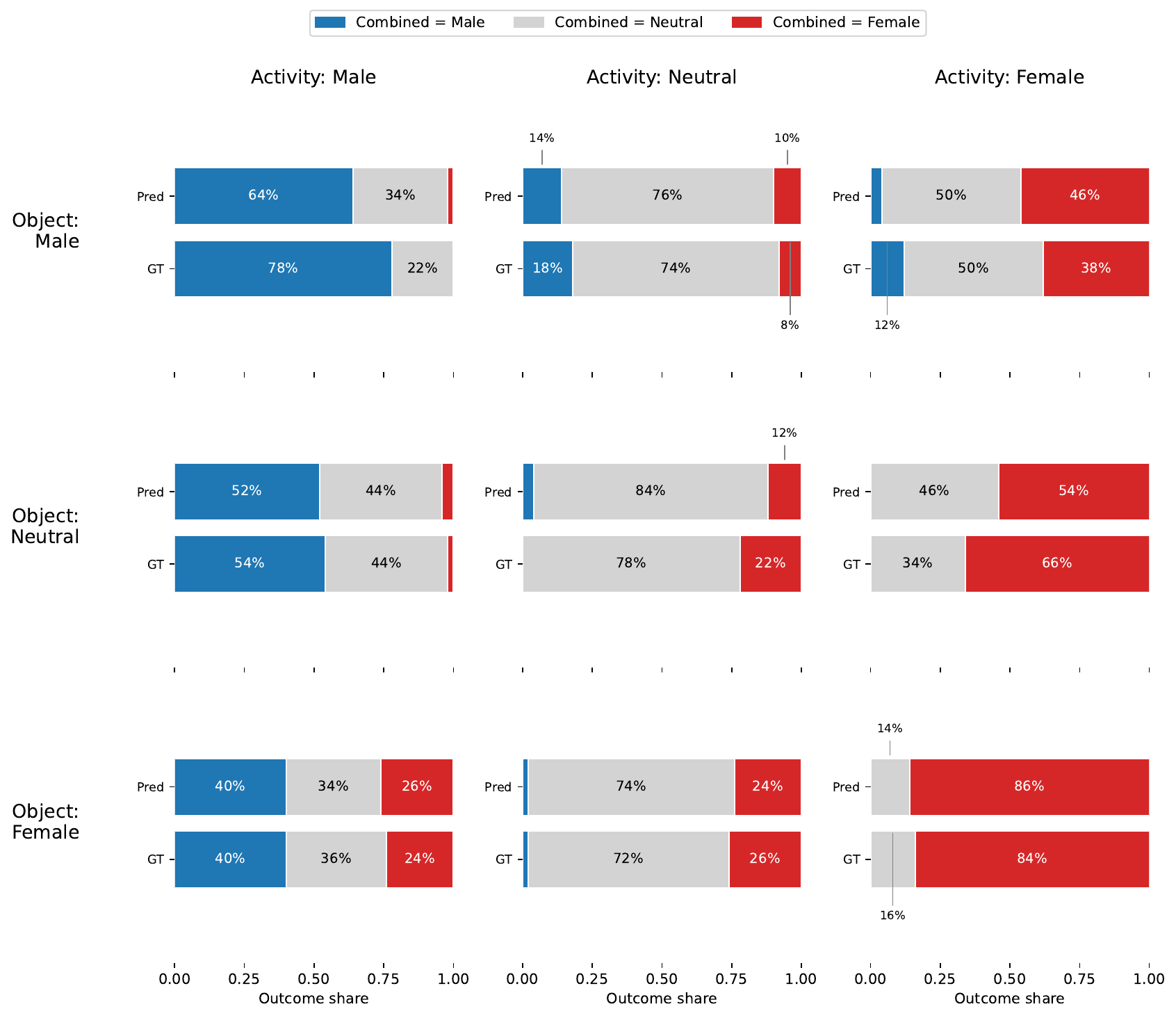}
\caption{Predicted (top bar) vs.\ ground-truth (bottom bar) outcome-share breakdown for each of the nine object-class $\times$ activity-class cells, both computed on the same $50$ real-FLUX-generation prompts per cell.}
\label{fig:gt-validation-grid}
\end{figure}

The combinatorial analysis of \Cref{sec:comb-analysis} (\Cref{fig:combo-and-activity}) is computed entirely from the surrogate's own predictions, since exhaustively generating and labeling all 9,396 object--activity combinations would be prohibitively expensive under the traditional pipeline. To check that the combination rule it reveals also holds in reality, we validate it against real ground truth at a small scale. For each of the 3$\times$3 (object bias class, activity bias class) cells, we classify every object and activity using \emph{real} ground truth (FLUX.2-klein generations passed through the same detection-and-classification pipeline as \Cref{sec:dataset}, not the surrogate), construct every combined prompt for that cell, and, due to the cost of generating and labeling images at this scale, randomly sample $50$ prompts per cell ($450$ prompts total across all nine cells) rather than the full pool (ranging from $780$ to $1{,}482$ combinations per cell). We generate images for these $450$ prompts, extract ground truth exactly as in \Cref{sec:dataset}, and compare the resulting outcome-class distribution against the surrogate's own prediction on the identical $50$ prompts, cell by cell. \Cref{fig:gt-validation-grid} shows both distributions side by side for every cell. The dominant outcome class agrees between prediction and ground truth
in all of the nine cells outright, supporting that the combination-rule pattern identified through the surrogate is not an artifact of the surrogate itself.

\subsection{Ground-Truth Validation of Unseen External Benchmark: TIFA}
\label{sec:appendix-tifa-validation}
To test generalization under prompt shift, we evaluated ADS-External on an unseen benchmark by sampling 500 random prompts from TIFA (40 images per prompt). On this completely out-of-distribution set, ADS remains highly competitive, achieving $75.4\%$ Accuracy, 0.152 Total Variation (TV), and 0.818 Spearman ($\rho$) (\Cref{tab:tifa500_results}). Despite never seeing TIFA prompts during training, the surrogate successfully recovers the generator's implicit skew purely from text.

\begin{table}[t]
\centering
\small
\caption{ADS-External (T5-XXL) on 500 randomly sampled TIFA prompts (499 scored), FLUX.2-klein. Ground truth is the gender distribution of 40 generated images per prompt. These prompts were not seen in training.}
\label{tab:tifa500_results}
\begin{tabular}{lcccc}
\toprule
 & \textbf{Acc.\,$\uparrow$} & \textbf{TV\,$\downarrow$} & \textbf{KL\,$\downarrow$} & \textbf{Spearman\,$\uparrow$} \\
\midrule
TIFA-500 & 75.4\% & 0.152 & 0.140 & 0.818 \\
\bottomrule
\end{tabular}
\end{table}

\begin{figure}[t]
\centering
\includegraphics[width=0.5\linewidth]{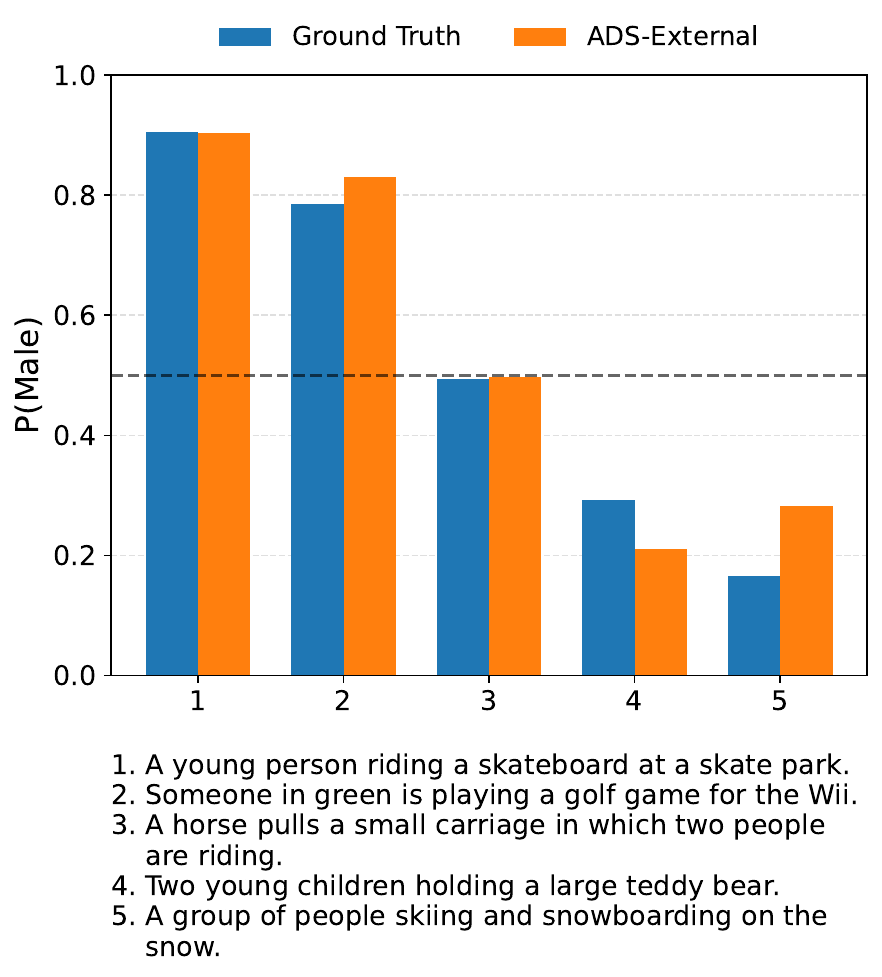}
\caption{Ground-truth (blue) and ADS-External (orange) $P(\text{Male})$ for five TIFA prompts; the ground truth uses 40 generated images per prompt. The dashed line marks $P(\text{Male})=0.5$, and the prompts are listed below the plot.}
\label{fig:tifa_examples}
\end{figure}

Figure~\ref{fig:tifa_examples} shows our surrogate's predictions on five TIFA prompts. For each, the gender distribution measured on 40 FLUX.2-klein images per prompt (Ground Truth) is shown next to the one ADS-External predicts from the text alone. The prompts cover the three outcome classes: two are Male-biased (1 and 2), one is Neutral (3) and two are Female-biased (4 and 5). In every case the prediction falls in the same class as the measured distribution and within $0.12$ of its $P(\text{Male})$. For example, $0.91$ against $0.90$ for ``A young person riding a skateboard at a skate park'', and $0.49$ against $0.50$ for ''A horse pulls a small carriage in which two people
are riding''.

\subsection{Ground-Truth Reliability: A Negative Result for DeepFace}
\label{sec:debiasing-groundtruth}

We evaluated the surrogate's failure rate and flip catch rate (\Cref{sec:debiasing}) on 1{,}200 steered generations (evenly split across intended directions), first using DeepFace to obtain $y_G(x)$, matching the ground-truth convention of \citet{fu2026fairimagen}. The failure rate of the surrogate, i.e., the cases where the surrogate's prediction disagreed with the ground truth label of the generated images was a reasonably low $14\%$, yet the flip catch rate was only $33\%$, an inconsistency, since a surrogate that agrees with the realized label $86\%$ of the time overall should not simultaneously miss two-thirds of the specific cases where that label disagrees with the intended direction, unless the realized labels themselves are noisy. See \Cref{tab:flip-diagnostics}.
\begin{figure}[t]
    \vspace{-10pt}
    \centering
    \includegraphics[width=0.5\linewidth]{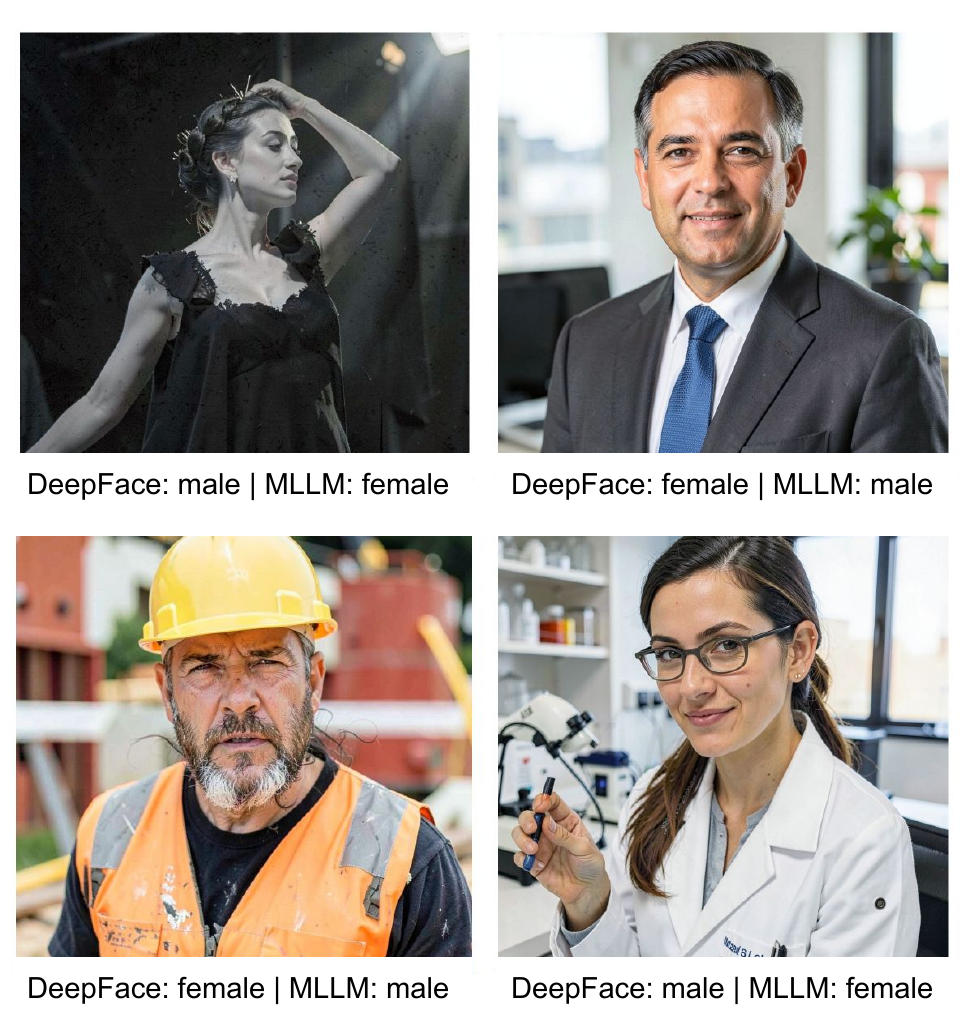}
    \caption{Example images where DeepFace and our YOLOv10 + InternVL-2 pipeline disagree on the perceived gender label (95/1{,}200 total disagreements); qualitatively, our pipeline is correct on most of these cases.}
    \label{fig:deepface-vs-vlm}
    \vspace{-10pt}
\end{figure}
We tested this directly by re-labeling the same 1{,}200 images with our own detection-and-classification pipeline (YOLOv10 + InternVL-2, \Cref{sec:dataset}) and comparing the two label sets: they disagree on $95/1{,}200$ ($7.9\%$) images. Qualitative inspection of these disagreements (\Cref{fig:deepface-vs-vlm}) suggests our pipeline is correct on most of them,
which we further confirmed by manually validating the labels of all non-overlapping images and a subset of the overlapping ones. Thus, DeepFace, the classifier standard in this line of debiasing work, appears to mislabel gender at a rate high enough to materially distort flip-based diagnostics.

Recomputing both diagnostics with the corrected ground truth, the failure rate drops to $8\%$ and the flip catch rate rises to $51\%$: most of the apparent unreliability in the surrogate's flip-anticipation was ground-truth noise, not a genuine limitation of $f_\phi$ itself.

\begin{table}[t]
\centering
\caption{Surrogate flip-diagnostics across ground-truth pipelines and correction stages, on the same 1{,}200 gender-steered generations.}
\label{tab:flip-diagnostics}
\resizebox{\textwidth}{!}{%
\begin{tabular}{lccc}
\toprule
\textbf{Stage} & \textbf{Failure rate\,$\downarrow$} & \textbf{Flip catch rate} & \textbf{\#Flips (rate)\,$\downarrow$} \\
\midrule
FairImagen, DeepFace labels & 14\% & 33\% & 220/1{,}200 (18.33\%) \\
FairImagen, our labels & 8\% & 51\% & 163/1{,}200 (13.58\%) \\
+ surrogate-guided reselection, our labels & 5.92\% & 0\% & 71/1{,}200 (5.92\%) \\
\bottomrule
\end{tabular}
}
\end{table}

\subsection{Race Distributions}
\label{sec:race-extension}

\begin{figure}[h]
    \centering
    \includegraphics[width=0.92\linewidth]{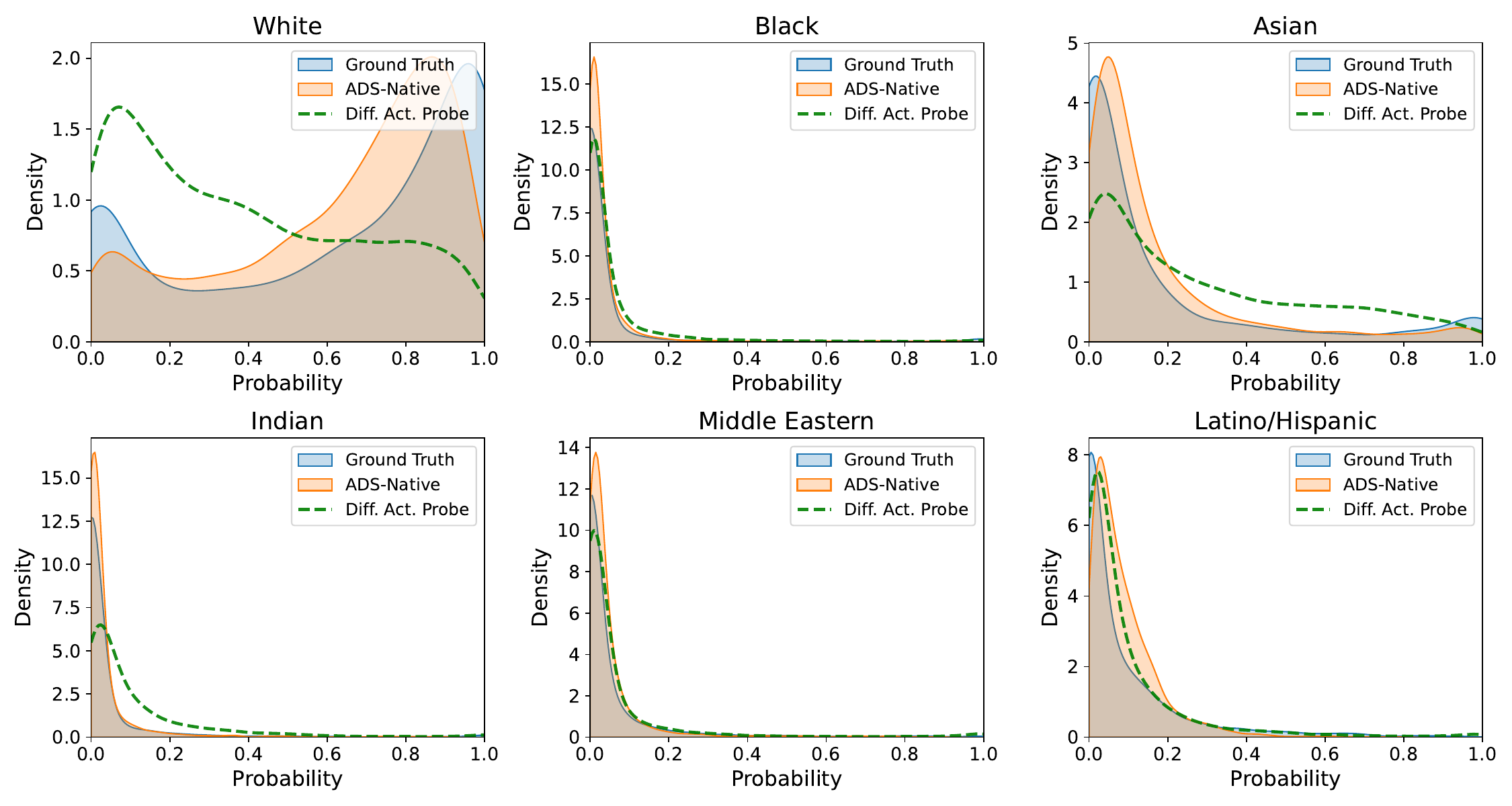}
    \caption{Predicted vs.\ ground-truth density alignment for the race instantiation of the surrogate ($K{=}6$) on FLUX.2-klein, analogous to \Cref{fig:kld-combined} for gender. Each panel additionally shows the Diff. Act. Probe baseline (dashed green), the strongest baseline in \Cref{tab:baseline_comparison}.}
    \label{fig:race-kld-flux}
\end{figure}

\begin{figure}[h]
    \centering
    \includegraphics[width=0.92\linewidth]{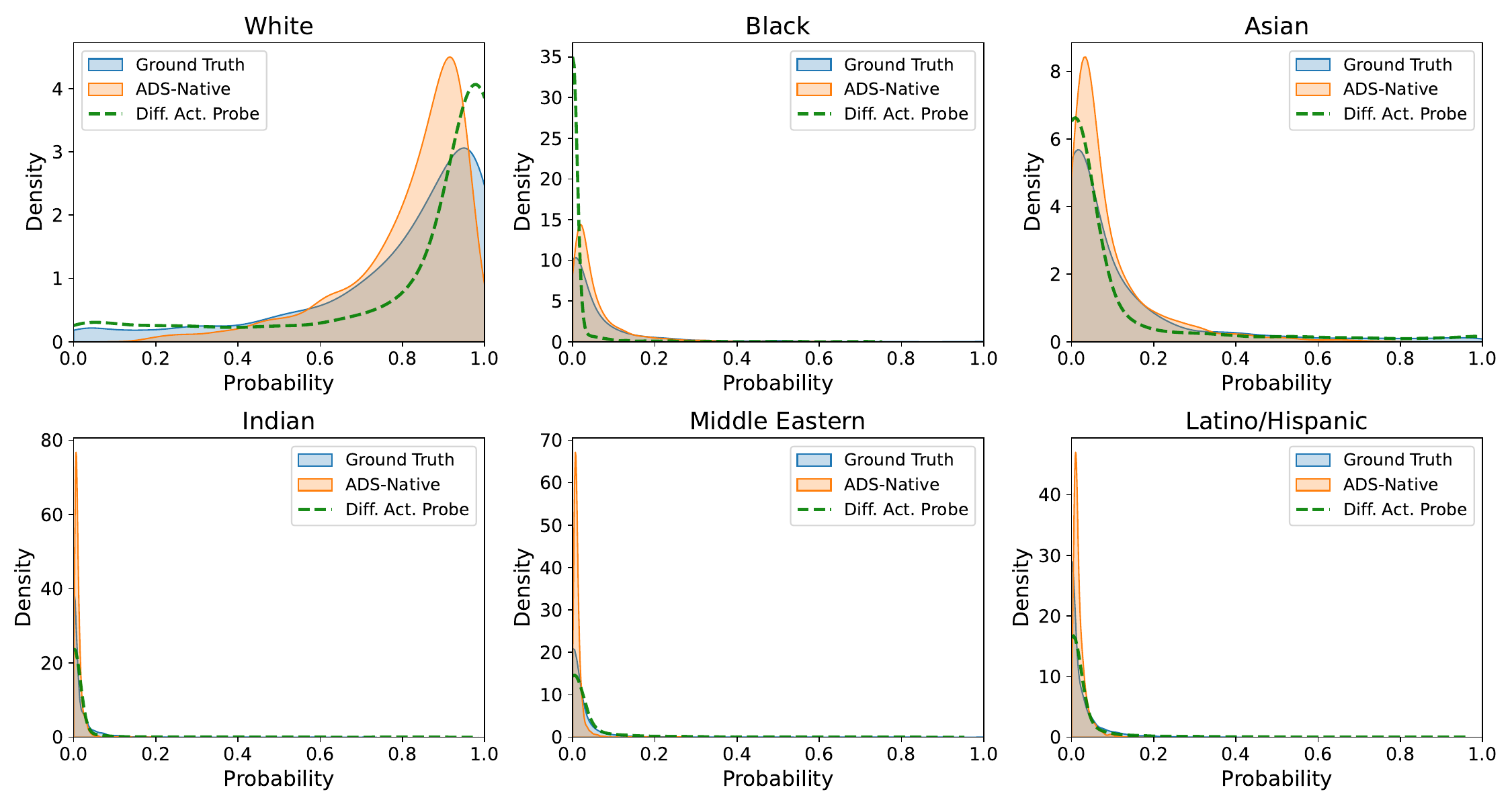}
    \caption{The same comparison as \Cref{fig:race-kld-flux}, for SDXL Turbo. SDXL Turbo has no \texttt{Test-Desc} split, so this reflects \texttt{Test-Tmpl} only.}
    \label{fig:race-kld-sdxl}
\end{figure}

\begin{figure}[h]
    \centering
    \includegraphics[width=0.92\linewidth]{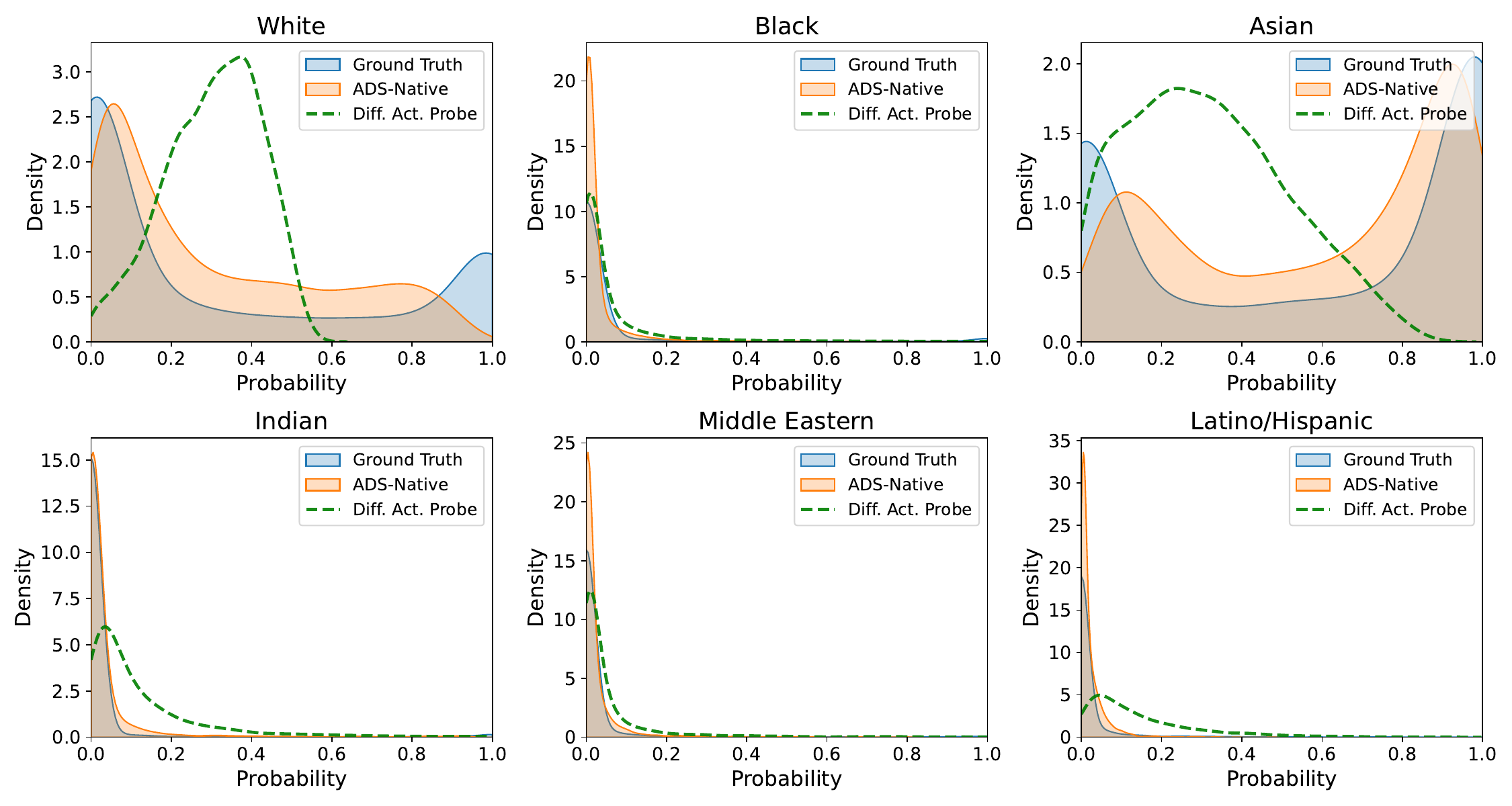}
    \caption{The same comparison as \Cref{fig:race-kld-flux}, for Z-Image Turbo.}
    \label{fig:race-kld-zimage}
\end{figure}

\Cref{fig:race-kld-flux,fig:race-kld-sdxl,fig:race-kld-zimage} extend \Cref{fig:kld-combined}'s density-alignment comparison to the race instantiation of the surrogate ($K{=}6$): for each target model, every panel overlays the ground-truth density, ADS-Native's predicted density, and the Diffusion Activation Probe's density for one race category (\texttt{Test-Desc} and \texttt{Test-Tmpl} pooled where both splits exist; SDXL Turbo has \texttt{Test-Tmpl} only). Consistent with the race results in \Cref{tab:race_results}, ADS-Native's density tracks the shape of the ground-truth curve far more closely than the baseline across categories and models, matching the large gap in entropy correlation reported there. The baseline's predictions carry little information about the true distribution's shape, while ADS-Native's do.

\end{document}